\pdfoutput=1
\documentclass[10pt,twocolumn,letterpaper]{article}

\usepackage[pagenumbers]{cvpr}

\usepackage{booktabs,colortbl,makecell,multirow}
\usepackage{multicol}
\definecolor{groupblue}{RGB}{232,239,245}

\AddToHook{env/equation/begin}{%
    \setlength{\abovedisplayskip}{3pt}%
    \setlength{\belowdisplayskip}{\abovedisplayskip}%
    \setlength{\abovedisplayshortskip}{\abovedisplayskip}%
    \setlength{\belowdisplayshortskip}{\abovedisplayskip}%
}

\definecolor{cvprblue}{rgb}{0.21,0.49,0.74}
\usepackage[
    pagebackref,
    breaklinks,
    colorlinks,
    allcolors=cvprblue
]{hyperref}

\def\confName{CVPR}
\def\confYear{2027}

\title{GenByCode: Can Coding Agents Do the Job of Image Generation Models?}

\author{%
Tianqi You\textsuperscript{1}\quad
Yueyang Ding\textsuperscript{3}\quad
Hongmin Zhan\textsuperscript{1}\quad
Qiang Zhang\textsuperscript{1}\\
Lifeng Chen\textsuperscript{2}\quad
Sen Tao\textsuperscript{1}\quad
Jiawei Liu\textsuperscript{1,\textdagger}\quad
Zheng-Jun Zha\textsuperscript{1}\\[0.5em]
\textsuperscript{1}University of Science and Technology of China, 
\textsuperscript{2}University of Georgia,\\
\textsuperscript{3}University of the Chinese Academy of Sciences
}

\makeatletter
\let\cvproriginalmaketitle\@maketitle
\renewcommand{\@maketitle}{%
    \cvproriginalmaketitle
     \vspace*{-18pt}
    \begin{minipage}{\textwidth}
    \captionsetup{type=figure}
    \centering
    \includegraphics[
        width=0.85\textwidth,
        height=0.75\textheight,
        keepaspectratio
    ]{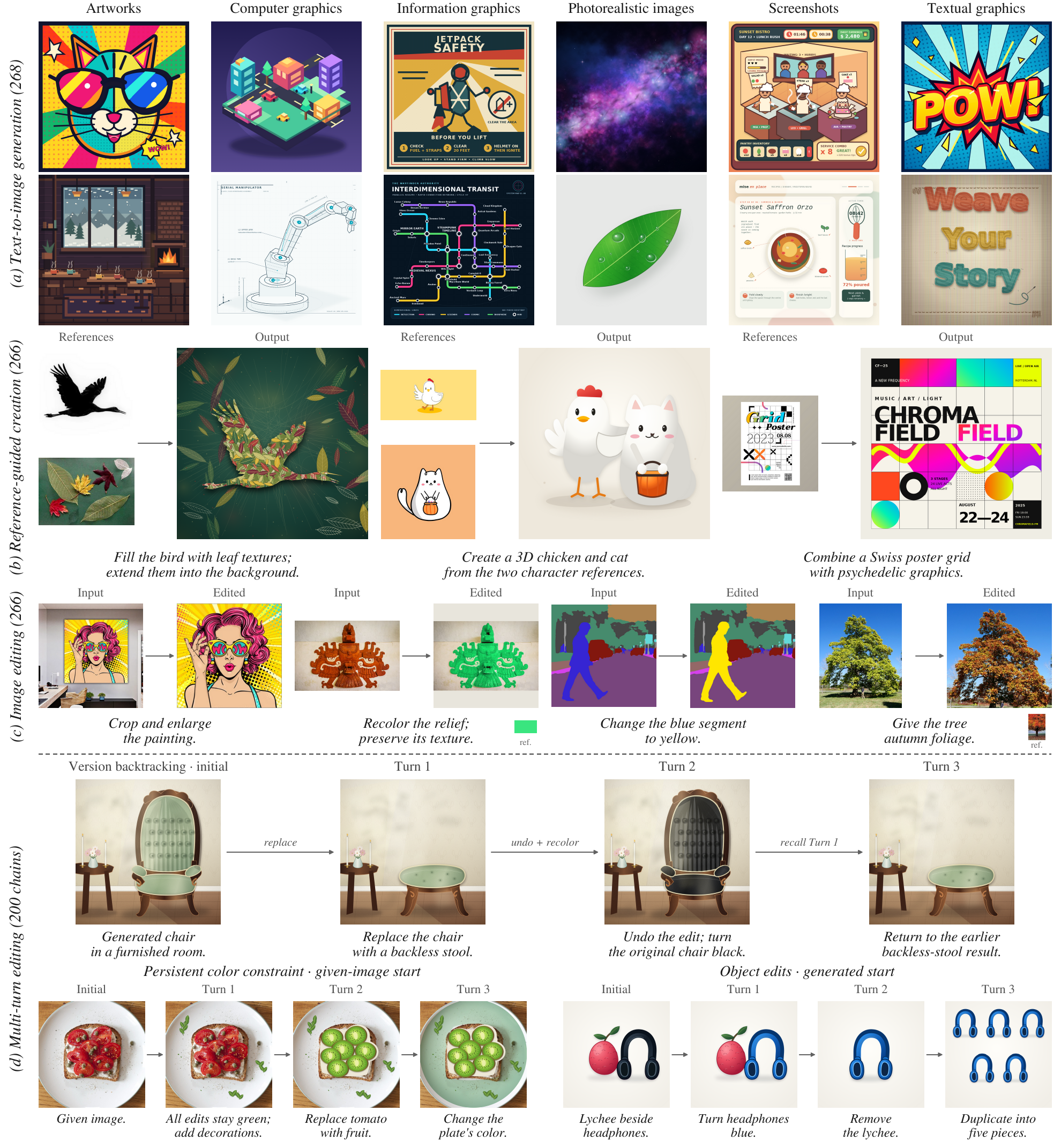}
    \caption{\textbf{Overview of EaselBench.}
        Representative examples from four task tracks:
        (a) text-to-image generation (268 tasks), shown across the six visual domains;
        (b) reference-guided creation (266 tasks), based on one or more reference images;
        (c) image editing (266 tasks), applying instructed changes to input images;
        and (d) multi-turn editing chains, which illustrates version backtracking,
        persistent constraints, and sequential object edits.
        All model outputs are produced by GPT-6 Astra under DrawTrace.}
    \label{fig:easelbench_overview}
\end{minipage}
    \par
}
\makeatother

\usepackage{tcolorbox}
\tcbuselibrary{skins,breakable}
\usepackage{fvextra}

\ifdefined\DeclareUnicodeCharacter
  \DeclareUnicodeCharacter{2264}{\ensuremath{\leq}}
  \DeclareUnicodeCharacter{2192}{\ensuremath{\to}}
\fi
\DeclareMathSizes{8.4}{8.4}{6}{5}

\newenvironment{PromptBox}[1]
  {%
    \fvset{
      fontsize=\fontsize{8.4}{11.5}\selectfont,
      fontfamily=\rmdefault,
      formatcom=\fontencoding{T1}\selectfont,
      vspace=0pt,
      breaklines=true,
      breakafter={-/},
      breaksymbolleft={},
      breaksymbolright={},
    }%
    \begin{tcolorbox}[
      enhanced,
      breakable,
      colback=black!2,
      colframe=black!15,
      colbacktitle=black!2,
      coltitle=black,
      fonttitle=\bfseries\fontsize{12}{14}\selectfont,
      boxrule=0.45pt,
      arc=2mm,
      left=4mm,
      right=4mm,
      top=2mm,
      bottom=2.5mm,
      toptitle=2mm,
      bottomtitle=1mm,
      titlerule=0pt,
      before skip=2.5mm,
      after skip=2.5mm,
      pad at break*=2mm,
      title={#1},
      title after break={#1\space(continued)},
    ]%
  }
  {\end{tcolorbox}}

\begin{document}

\raggedbottom

\maketitle
\begingroup
\renewcommand{\thefootnote}{\fnsymbol{footnote}}
\footnotetext[2]{Corresponding author.}
\endgroup
\begin{abstract}
Recent work has explored the potential of coding agents for programmatic image generation with an inspectable creation process. However, prior benchmarks for programmatic drawing focus on structured graphics (e.g., icons, diagrams, charts, and 3D scenes) and assess them with format-specific metrics. Consequently, they cannot directly compare coding agents against image generative models (IGMs), leaving open whether coding agents can take over the job of IGMs on open-ended, high-quality image synthesis and where their strengths and limitations lie. In this work, we introduce EaselBench, a 1,000-task benchmark for evaluating coding agents and IGMs within a unified framework. Its tasks span diverse scenarios, from icons and information graphics to posters and photorealistic images, and from single-turn creation to multi-turn editing chains. Coding agents draw through a harness, and existing coding harnesses are predominantly built for software engineering rather than image creation. We therefore present DrawTrace, a harness for programmatic image generation that combines adaptive selection and composition of drawing representations, on-demand multimodal memory for intermediate evidence, and Render-Grounded Revision guided by an independent visual critic. Notably, on GPT-6.1 Sol, DrawTrace reduces token usage by 76.3\% relative to Codex while improving the overall score by 1.78\%. Our comprehensive evaluation of 10 MLLMs and 3 IGMs yields clear findings: while some coding agents outperform Seedream on information graphics and screen-like visuals, they trail it on art and photographic imagery, with the largest gap in aesthetic quality, and typically cost far more than IGMs. Overall, coding agents trail IGMs in aggregate quality and generation cost, while their strengths in information graphics and long-horizon editing motivate further exploration of hybrid image-generation systems. Our code is available at: \url{https://github.com/goupup-ai/GenByCode}.
\end{abstract}

\section{Introduction}
\label{sec:intro}

Advanced image generation is mainly achieved by specialized generative models, e.g., diffusion models~\cite{ddpm2020,ldm2022,dit2023,sd3_2024}, autoregressive image models and unified text-to-image generators~\cite{parti2022,llamagen2024,var2024,emu3_2026,transfusion2025,januspro2025,bagel2025}. Meanwhile, rapid advances in multimodal large language models (MLLMs)~\cite{gpt4o2024,qwen25vl2025,gemini25_2025,kimik25_2026} across semantic understanding, reasoning, and code generation have empowered coding agents to excel at complex programming tasks~\cite{swebench2024,sweagent2024,openhands2025}, and recent work has explored their potential for programmatic image generation~\cite{starvector2023,internsvg2025,easel2026}. MLLMs can create images by writing code in SVG, HTML/CSS, or canvas APIs, rendering the results, and iteratively revising the code in response to visual feedback or subsequent user instructions. Recent work has broadened such code-based drawing beyond structured graphics to explore natural-image generation and the editing of existing images, bringing coding agents into the task scope of general image generative models (IGMs). This expansion raises a central question: \emph{can coding agents truly do the job of IGMs?}

Answering this question requires evaluating coding agents across the full spectrum of visual creation. Nevertheless, most prior benchmarks target only structured graphics and score outputs with format-specific metrics. Typical tasks cover icons, diagrams, charts, and 3D scenes written in SVG, TikZ, plotting scripts, or Blender~\cite{starvector2023,svgenius2025,internsvg2025,sgpgenbench2025,rapidata2026,automatikz2024,detikzify2024,scimage2025,plot2code2024,chartmimic2024,blendergym2025,codebench3d_2026}. Related efforts on layered vectorization~\cite{slider2026,layertracer2025,amodalsvg2026} and closed-loop canvas painting~\cite{easel2026} only reconstruct a reference image. Beyond structured graphics, open-ended image synthesis is instead covered by benchmarks for IGMs, spanning text-to-image generation~\cite{imagen2022,geneval2023,t2icompbench2023} as well as single- and multi-turn editing~\cite{magicbrush2023,imgedit2025,edival2025}. However, these benchmarks exclusively evaluate IGMs rather than coding agents, leaving programmatic drawing systematically untested against IGMs across diverse scenarios, from icons to photorealistic images and from single-turn creation to multi-turn editing chains, so the question above remains open.

\begin{table}[]
    \caption{EaselBench is the only benchmark that evaluates both paradigms on open-ended images across creation and editing. \emph{Open-ended}: covers natural images beyond structured graphics. \emph{T2I}, \emph{Ref}, \emph{Edit}, \emph{Multi-turn}: text-to-image generation, reference-guided creation, editing of a given image, and multi-turn editing. $\dagger$ edits source code or a 3D scene instead of a given image.}
    \label{tab:benchmark_comparison}
    \centering
    \scriptsize
    \setlength{\tabcolsep}{0.35pt}
    \begin{tabular*}{\linewidth}{@{\extracolsep{\fill}}l@{\hspace{3pt}}l*{7}{c}@{}}
        \toprule
        \multicolumn{1}{c}{{Benchmark}} &
        \multicolumn{1}{c}{{Output}} &
        {\fontsize{6}{7.2}\selectfont MLLMs} &
        {\fontsize{6}{7.2}\selectfont IGMs} &
        {\fontsize{6}{7.2}\selectfont Open-ended} &
        {\fontsize{6}{7.2}\selectfont T2I} &
        {\fontsize{6}{7.2}\selectfont Ref} &
        {\fontsize{6}{7.2}\selectfont Edit} &
        {\fontsize{6}{7.2}\selectfont Multi-turn} \\
        \midrule
        \rowcolor{groupblue}
        \multicolumn{9}{@{}c@{}}{\emph{Programmatic drawing}} \\
        \midrule
        \multicolumn{1}{c}{SVG-Bench~\cite{starvector2023}} &
        \multicolumn{1}{c}{SVG} &
        $\checkmark$ & $\times$ & $\times$ & $\checkmark$ & $\checkmark$ & $\times$ & $\times$ \\
        \multicolumn{1}{c}{SVGenius~\cite{svgenius2025}} &
        \multicolumn{1}{c}{SVG} &
        $\checkmark$ & $\times$ & $\times$ & $\checkmark$ & $\checkmark$ & $\checkmark$\rlap{$^{\dagger}$} & $\times$ \\
        \multicolumn{1}{c}{DaTikZ~\cite{automatikz2024}} &
        \multicolumn{1}{c}{TikZ} &
        $\checkmark$ & $\times$ & $\times$ & $\checkmark$ & $\times$ & $\times$ & $\times$ \\
        \multicolumn{1}{c}{ChartMimic~\cite{chartmimic2024}} &
        \multicolumn{1}{c}{Plotting code} &
        $\checkmark$ & $\times$ & $\times$ & $\times$ & $\checkmark$ & $\times$ & $\times$ \\
        \multicolumn{1}{c}{BlenderGym~\cite{blendergym2025}} &
        \multicolumn{1}{c}{Blender} &
        $\checkmark$ & $\times$ & $\times$ & $\times$ & $\checkmark$ & $\checkmark$\rlap{$^{\dagger}$} & $\times$ \\
        \multicolumn{1}{c}{EASEL~\cite{easel2026}} &
        \multicolumn{1}{c}{Canvas strokes} &
        $\checkmark$ & $\times$ & $\checkmark$ & $\times$ & $\checkmark$ & $\times$ & $\times$ \\
        \midrule
        \rowcolor{groupblue}
        \multicolumn{9}{@{}c@{}}{\emph{Image generation and editing}} \\
        \midrule
        \multicolumn{1}{c}{EdiVal-Agent~\cite{edival2025}} &
        \multicolumn{1}{c}{Pixels} &
        $\times$ & $\checkmark$ & $\checkmark$ & $\times$ & $\times$ & $\checkmark$ & $\checkmark$ \\
        \multicolumn{1}{c}{ImagenWorld~\cite{imagenworld2026}} &
        \multicolumn{1}{c}{Pixels} &
        $\times$ & $\checkmark$ & $\checkmark$ & $\checkmark$ & $\checkmark$ & $\checkmark$ & $\times$ \\
        \midrule
        \multicolumn{1}{c}{\textbf{EaselBench (ours)}} &
        \multicolumn{1}{c}{Any} &
        $\checkmark$ & $\checkmark$ & $\checkmark$ & $\checkmark$ & $\checkmark$ & $\checkmark$ & $\checkmark$ \\
        \bottomrule
    \end{tabular*}
\end{table}

Building on the aforementioned limitations, we introduce EaselBench, which evaluates coding agents and IGMs within a unified framework. As illustrated in \cref{fig:easelbench_overview}, EaselBench comprises 1,000 tasks in four tracks: 268 text-to-image tasks, 266 reference-guided creation tasks with one or more reference images, 266 edits of a given image, and 200 multi-turn editing chains, across scenarios that range from icons and information graphics to posters and photorealistic images. Each task is defined solely by its input (an instruction with optional reference images) and output (a final image), which makes EaselBench agnostic to how the image is produced. A single image-level protocol can thus evaluate both agent-rendered outputs and IGM generations on equal terms, a comparison that neither format-specific nor IGM-only benchmarks support (\cref{tab:benchmark_comparison}). Tasks are manually curated to cover six visual domains, and each is verified through individual human review. In the multi-turn track, every edit must carry out the current instruction while keeping everything it does not ask to change, including earlier edits that still apply, so a chain tests what a single prompt cannot: whether a system can change one part of an image while leaving the rest intact. Each output is scored for instruction relevance, aesthetic quality, content coherence and artifact control, and each chain receives a gated score (G-score) based on failure propagation~\cite{vincie2025,mtedit2026}.

A coding agent draws through a harness, and the harness shapes what it can produce. Existing coding harnesses are predominantly built for software engineering rather than image creation~\cite{sweagent2024,openhands2025,codex2025}, so we present DrawTrace, a unified harness for coding agents to create and edit images, built around a Designer that writes and revises the code and a Reviewer that inspects each render. The Designer can select drawing representations to suit each task, combine them within an image, and adapt its choices during refinement. An on-demand multimodal memory stores each version as code paired with its render, so the Designer and Reviewer retrieve earlier versions only when needed instead of carrying the full history in context. Through Render-Grounded Revision, each render goes to the Reviewer, an independent visual critic that sees only the rendered image and the user's instruction, not the Designer’s context, and its critique drives the next revision. Compared with Codex on four models, DrawTrace scores higher on every one, most notably on editing, while using up to 76.3\% fewer tokens, almost all of them saved on input.

Through our evaluation of 10 MLLMs as coding agents under DrawTrace and 3 advanced IGMs, we uncover four key insights: (1) Some coding agents outperform Seedream~\cite{seedream5_2026} on information graphics and screen-like visuals, but trail it on art and photographic imagery, with the largest gap in aesthetic quality. This suggests that, with current drawing backends, translating visual knowledge into a drawing program is a bottleneck: a layout instruction maps directly onto executable constraints, whereas a material or style cue requires the agent to infer how many unspecified details should vary together and to encode those relations in code. (2) Both coding agents and IGMs score lower on single-turn editing than on text-to-image generation, and agents lose far more. Strikingly, the ordering reverses over long horizons: on editing chains of 10 to 20 steps, the two are nearly tied in per-step quality, yet agents complete substantially more chains. This suggests that agents struggle to recover an editable program from pixels, whereas IGMs lack a state that persists across edits. (3) Some agents fail to deliver any image within the budget on up to 27.6\% of tasks. Rather than occurring at random, these failures concentrate on the tasks where the other agent scores low. Scores must therefore be read together with failure rates, which reveals two distinct capabilities that are both required: Code-to-Visual (C2V) fidelity and Process-to-Completion (P2C) convergence. (4) Beyond quality, strong coding agents cost one to two orders of magnitude more per image than IGMs, with over 93\% of their tokens spent on re-reading context rather than on writing the program. Raising reasoning effort yields diminishing quality gains while the failure rate keeps rising. This suggests that coding agents cannot yet take over the job of IGMs in practice, but their strengths in structured visuals and long-horizon editing make combining the two paradigms a highly promising direction. Overall, our contributions are as follows:

\begingroup
\setlength{\parskip}{0pt}
\begin{itemize}[left=0pt]
\setlength{\itemsep}{0.5pt}
    \item \textbf{EaselBench.} We introduce EaselBench, a 1,000-task benchmark that unifies four task tracks and six visual domains, enabling consistent evaluation of coding agents and IGMs under a single image-level protocol (\cref{sec:easelbench}).
    \item \textbf{DrawTrace.} We present DrawTrace, a harness for programmatic image generation that pairs a Designer with an independent Reviewer and equips them with adaptive drawing representations and on-demand multimodal memory, outperforming Codex while cutting token usage by up to 76.3\% (\cref{sec:drawtrace}).
    \item \textbf{Comprehensive analysis.} We conduct a systematic evaluation comparing coding agents with IGMs across visual domains, editing horizons, and inference cost, uncovering their complementary strengths and identifying C2V and P2C as two distinct, jointly indispensable capabilities in programmatic image generation (\cref{sec:experiments}).
\end{itemize}
\endgroup

\section{Related work}
\label{sec:related_work}

\subsection{Image generation benchmarks}
\label{sec:related_image_benchmarks}

Text-to-image benchmarks assess human preference in DrawBench~\cite{imagen2022} and compositional alignment in GenEval~\cite{geneval2023} and T2I-CompBench++~\cite{t2icompbench2023}. Beyond single-shot synthesis, MagicBrush~\cite{magicbrush2023} introduces instruction-guided editing, EdiVal-Agent~\cite{edival2025} and MTEdit-Bench~\cite{mtedit2026} evaluate instruction following and preservation over sequential edits, and ImagenWorld~\cite{imagenworld2026} unifies generation, reference-guided composition, and editing. Yet these benchmarks evaluate native IGMs almost exclusively; EaselBench instead adopts a representation-agnostic, image-level protocol to compare coding agents and IGMs head-to-head across creation and multi-turn editing.

\subsection{Coding-based image generation}
\label{sec:related_coding_generation}

Programmatic visual generation has been benchmarked across specific formats: StarVector~\cite{starvector2023} (SVG-Bench) covers text- and image-to-SVG synthesis, SVGenius~\cite{svgenius2025} spans SVG understanding, editing, and generation, ChartMimic~\cite{chartmimic2024} evaluates chart-to-code generation, and BlenderGym~\cite{blendergym2025} targets 3D scene reconstruction and editing, while EASEL~\cite{easel2026} studies closed-loop tool-based painting primarily via reference reconstruction. Because these settings bind tasks and metrics to specific representations or reconstruction proxies, they do not cover open-ended synthesis. Paired with EaselBench, our DrawTrace harness—combining adaptive backend composition, on-demand multimodal memory, and independent visual critique—enables systematic study of how coding agents construct, revise, and render diverse visuals.
\section{EaselBench}
\label{sec:easelbench}

\begin{figure*}[t]
    \centering
    \includegraphics[width=\textwidth]{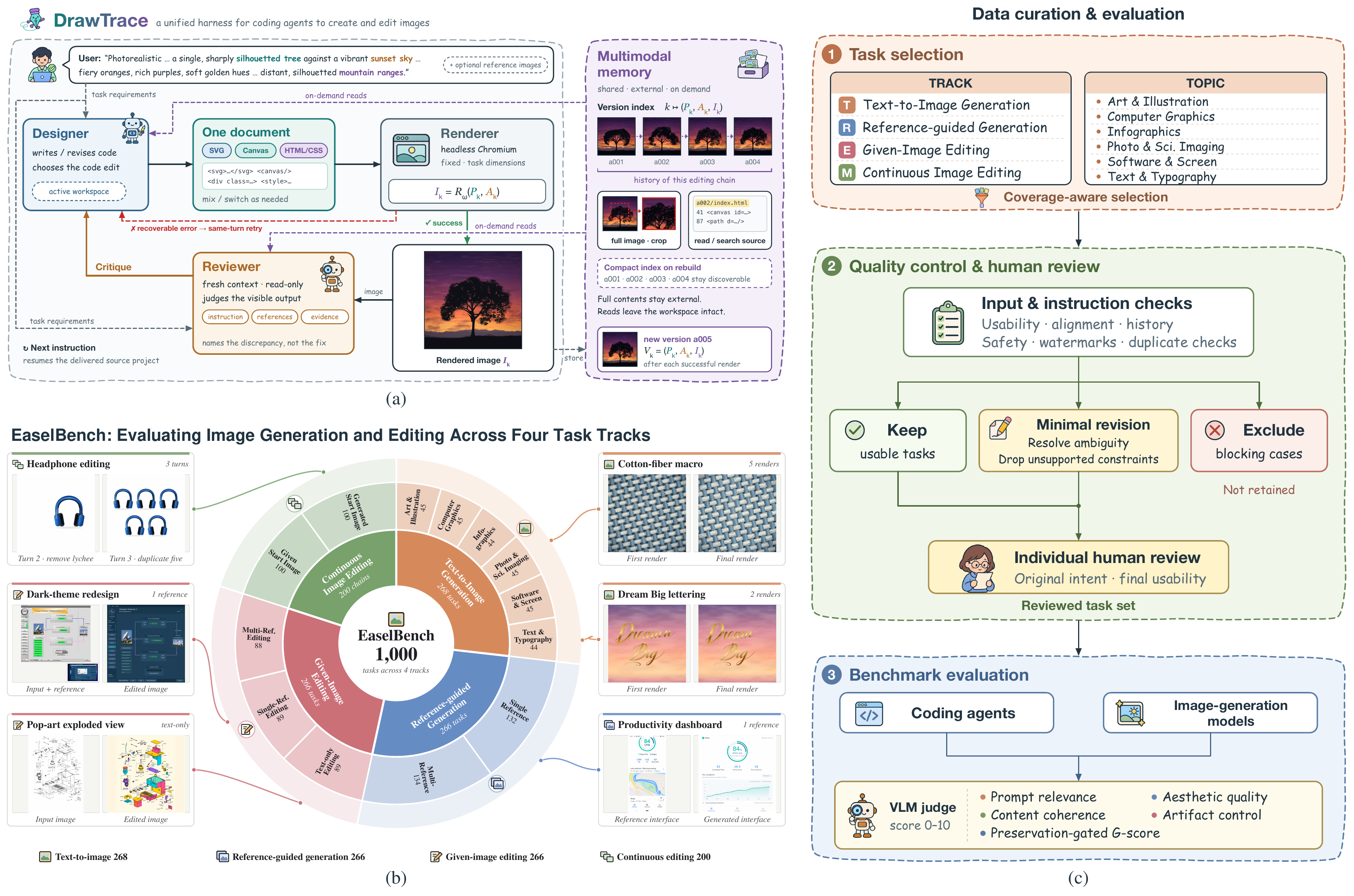}
    \caption{\textbf{Overview of EaselBench and DrawTrace.} (a) DrawTrace couples a Designer, a fixed renderer, and an independent Reviewer, with on-demand access to shared multimodal memory. (b) EaselBench comprises 1,000 tasks across four creation and editing tracks. (c) Data curation and evaluation combine coverage-aware task selection, quality control and individual human review, and a unified VLM-based scoring protocol with preservation-gated G-score for editing chains.}
    \label{fig:framework_overview}
\end{figure*}

We introduce \textbf{EaselBench}, a benchmark of 1,000 tasks spanning diverse creation and editing scenarios (\cref{fig:framework_overview}), and each task specify only textual and visual inputs alongside the desired visual outcome, leaving systems free to synthesize pixels directly or render executable code. By combining four progressive task tracks—from single-turn generation to multi-turn editing—with six visual domains under a unified image-level evaluation protocol, EaselBench enables systematic cross-paradigm evaluation across task formulation, dataset curation, and quality assessment.

\vspace{-12pt}
\paragraph{Task formulation.}
To capture diverse creation and editing workflows, EaselBench unifies 800 single-turn tasks and 200 multi-turn chains under a common instruction-driven framework: each turn is conditioned on a natural-language instruction $c_{\text{ins}}$, optionally accompanied by auxiliary visual inputs—a source image $I_{\text{src}}$ or a set of reference images $\mathcal{I}_{\text{ref}}$—and yields a single output image. Varying the conditioning inputs and interaction horizon defines four tracks. Text-to-Image Generation (T2I) conditions synthesis on $c_{\text{ins}}$ alone. Reference-guided Generation (Ref-Gen) synthesizes a new image conditioned on $(c_{\text{ins}}, \mathcal{I}_{\text{ref}})$, whereas Given-Image Editing (Img-Edit) directly modifies a provided $I_{\text{src}}$ under $c_{\text{ins}}$ (optionally with $\mathcal{I}_{\text{ref}}$). Continuous Image Editing (Cont-Edit) chains $T \in [2, 5]$ sequential edits $\{c_{\text{ins}}^{(t)}\}_{t=1}^{T}$, initialized either from a given image $I_0$ (Cont-Edit-Given) or from a system-generated image $I_0$ (Cont-Edit-Self); operating on its previous output $I_{t-1}$ at turn $t$, each edit must fulfill $c_{\text{ins}}^{(t)}$ while preserving unmentioned regions and valid prior modifications. For longer horizons, we further introduce EaselBench-M$^{*}$, an auxiliary suite of extended editing chains outside the core 1,000 tasks (\cref{sec:editing_horizons}).

\vspace{-12pt}
\paragraph{Benchmark construction.}
To construct EaselBench, we curate source tasks and visual assets from ten established benchmarks~\cite{imagenworld2026,cmigbench2024,imugbench2026,edival2025,magicbrush2023,imgedit2025,weave2025,lmebench2026,tailsteer2026,bizgeneval2026} through a combination of stratified sampling, automated auditing, and expert human verification. To reflect diverse real-world applications, EaselBench spans six visual domains---art and illustration, computer graphics, infographics, photo and scientific imaging, software and screens, and text and typography---with full domain coverage across most tracks (\cref{fig:framework_overview}(b)). To ensure balanced representation, we stratify the raw pool by task form and visual domain and sample candidates uniformly across every non-empty task--domain combination.We then filter and refine them via a multi-MLLMs auditing pipeline, and finalize the benchmark through independent review by five expert annotators. In total, EaselBench comprises 1,000 curated tasks(\cref{fig:framework_overview}(c)).

\vspace{-12pt}
\paragraph{Evaluation protocol.}
Both paradigms deliver standard images through a shared task interface, all outputs are evaluated under a unified criterion. Following VLM-as-a-judge protocols~\cite{viescore2024,imagenworld2026}, we employ Qwen3.7-Plus~\cite{qwen37_2026} with rubric-anchored $[0, 10]$ scales across four dimensions: \emph{instruction relevance}, \emph{aesthetic quality}, \emph{content coherence}, and \emph{artifact control}, taking their mean as the task score for single-turn tracks (T2I, Ref-Gen, and Img-Edit). Crucially, the judge is conditioned on the visual inputs—$\mathcal{I}_{\text{ref}}$ for Ref-Gen and $I_{\text{src}}$ (plus optional $\mathcal{I}_{\text{ref}}$) for Img-Edit—so that unrequested alterations to $I_{\text{src}}$ directly penalize instruction relevance. For Cont-Edit chains, however, simply averaging step scores would still reward subsequent turns that satisfy new instructions even after earlier content has been silently altered; we therefore adopt a gate-truncated \textbf{G-score} following the failure-propagation principle of VINCIE~\cite{vincie2025} and MTEdit~\cite{mtedit2026}. At turn $t$, given the initial image $I_0$, preceding outputs $\{I_1,\dots,I_{t-1}\}$, and cumulative instructions $\{c_{\text{ins}}^{(1)},\dots,c_{\text{ins}}^{(t)}\}$, the judge additionally scores \emph{content preservation} $p_t \in [0, 10]$ primarily against $I_{t-1}$—assessing whether unreferenced regions remain unchanged, prior valid edits persist, and cumulative drift from $I_0$ is avoided. Letting $s_t$ denote the four-dimension mean at turn $t$ and $r_t$ its instruction relevance (with $I_0$ ungraded), a $T$-turn chain truncates credit at the first turn $\tau$ violating either gate:
\begin{equation}
\scalebox{0.85}{$\displaystyle
\begin{gathered}
\text{G-score}=\frac{1}{T}\sum_{t=1}^{\tau-1}s_t, \\
\tau=\min\bigl(\{\,t\in\{1,\dots,T\}:r_t<7\lor p_t<7\,\}\cup\{T+1\}\bigr).
\end{gathered}
$}
\label{eq:gscore}
\end{equation}
Turn $\tau$ and all subsequent turns contribute zero while normalizing by the full horizon $T$; a chain achieves a full-chain pass only when no turn violates the gates ($\tau=T+1$).

\section{DrawTrace}
\label{sec:drawtrace}

DrawTrace is a unified harness for coding agents to create and edit images (\cref{fig:framework_overview}(a)). A Designer writes and revises the drawing code, and an independent Reviewer assesses each rendered image against the user’s instructions. Both agents can consult prior work through a shared multimodal memory.

\vspace{-12pt}
\paragraph{Flexible drawing representations.} The Designer selects a drawing representation to suit each task, combines representations within an image, and can introduce a different representation during refinement. For example, it can define a silhouette with SVG paths and later add texture with Canvas while preserving the contour. A supplied image can serve as a visual reference or as a local asset for masking, compositing, or selective redrawing. Canvas, SVG, and HTML/CSS share a single document. At each successful render $k$, a fixed headless Chromium renderer $\mathcal R_{\omega}$ captures the document at the task-specified dimensions $\omega$. DrawTrace pairs the resulting image $I_k$ with the source project $P_k$ and its local assets $A_k$ to form version $V_k$:
\begin{equation}
\scalebox{0.9}{$\displaystyle
I_k=\mathcal{R}_{\omega}(P_k,A_k),\quad V_k=(P_k,A_k,I_k).
$}
\label{eq:render_version}
\end{equation}

\vspace{-12pt}
\paragraph{On-demand multimodal memory.} DrawTrace maintains an external memory $\mathcal M$ indexed by the versions accessible in the current editing chain. When either agent requests historical material at step $t$, it selects a set $Q_t$ of version--operation pairs. An operation $q$ can retrieve a full image, inspect a spatial crop, or read or search source files from the selected version. The historical evidence returned for that request is:
\begin{equation}
\resizebox{0.90\linewidth}{!}{$\displaystyle
\mathcal{M}=\{\,k\mapsto V_k\,\},\quad
E_t=\bigl\{\operatorname{read}(\mathcal{M}[k],q)\mid(k,q)\in Q_t\bigr\}.
$}
\label{eq:memory_retrieval}
\end{equation}
When the active context is rebuilt, a compact index keeps earlier versions discoverable while their full contents remain in external memory. Retrieval leaves the current workspace intact: the Designer can reuse a component from an earlier draft, and the Reviewer can inspect that draft to assess what a later edit preserved. Each subsequent editing instruction starts from the project delivered for the preceding instruction.

\vspace{-12pt}
\paragraph{Render-Grounded Revision.} Unlike self-refinement, in which the same agent critiques and revises its own output~\cite{selfrefine2023,reflexion2023}, DrawTrace separates code generation from visual assessment through an independent Reviewer. If rendering fails because of a recoverable error, the Designer can correct it and retry within the same turn. Once rendering succeeds, DrawTrace ends the Designer’s turn and passes the rendered image $I_k$ directly to the Reviewer. Working in a fresh, read-only context, the Reviewer grounds its assessment of version $V_k$ in the image, the user’s instruction, and any relevant references or historical evidence. If the image needs revision, the Reviewer identifies the visible discrepancy and the Designer decides how to address it in code. This separation is intended to mitigate self-confirmation bias, preventing the Designer’s confidence in its own changes from substituting for visual evidence.

\section{Experiments}
\label{sec:experiments}

We conduct a comprehensive evaluation on 10 MLLMs as coding agents under DrawTrace and 3 IGMs on EaselBench. After the setup (\cref{sec:experimental_setup}), we compare DrawTrace with Codex (\cref{sec:harness_comparison}) and then present four findings from the comparison with IGMs: on visual domains (\cref{sec:visual_domains}), editing (\cref{sec:editing_horizons}), failures (\cref{sec:failures}), and cost (\cref{sec:cost_reasoning}).

\subsection{Experimental setup}
\label{sec:experimental_setup}
Ten MLLMs as coding agents are evaluated with DrawTrace (\cref{tab:main_results}) under the low reasoning effort setting: GPT-6 Astra and GPT-6 Luna~\cite{gpt6_2026}, GPT-6.1 Sol~\cite{gpt61_2026}, GPT-5.6 Sol~\cite{gpt56_2026}, Gemini-3.8 Flash~\cite{gemini38_2026}, Doubao 2.1 Lite~\cite{doubao21_2026}, DeepSeek-V4.1 Flash~\cite{deepseekv41_2026}, Kimi-K2.5~\cite{kimik25_2026}, GLM-5.3 Flash~\cite{glm53_2026}, and Qwen3.8-flash~\cite{qwen38_2026}. Their results are compared with three advanced IGMs: Qwen Image 3.0~\cite{qwenimage3_2026,qwenimage_2025}, Seedream 5.0 Flash~\cite{seedream5_2026,seedream4_2025}, and GPT Image 2~\cite{gptimage2_2026}.

\vspace{-12pt}
\paragraph{Budget and failures.} We allow a maximum of three attempts per task and impose a 1,800-second time limit for each step. A task that yields no image within this budget counts as a failure. Failed tasks are excluded from the scores, and the failure rate (\cref{tab:main_results}) is reported separately.

\vspace{-12pt}
\paragraph{Scoring and cost.} The overall score is computed by averaging across all scored tasks from the four tracks (T2I, Ref-Gen, Img-Edit, and Cont-Edit). Token counts and prices cover delivered outputs only and exclude the judge. Prices are reported per delivered image.

\begin{table*}[t]
    \caption{Results for ten coding agents under DrawTrace and three IGMs on EaselBench. T2I, Ref-Gen, Img-Edit, Cont-Edit: Text-to-Image Generation, Reference-guided Generation, Given-Image Editing, and Continuous Image Editing (scored by G-score); Rel., Aes., Coh., Art.: instruction relevance, aesthetic quality, content coherence, artifact control; Fail: share of tasks with no image delivered; Input, Output: input and output tokens in millions.}
    \label{tab:main_results}
    \centering
    \footnotesize
    \setlength{\tabcolsep}{1.5pt}
    \begin{tabular*}{\textwidth}{@{\extracolsep{\fill}}l*{13}{c}@{}}
        \toprule
        Model & Overall~$\uparrow$ & T2I~$\uparrow$ & Ref-Gen~$\uparrow$ & Img-Edit~$\uparrow$ & Cont-Edit~$\uparrow$ & Rel.~$\uparrow$ & Aes.~$\uparrow$ & Coh.~$\uparrow$ & Art.~$\uparrow$ & Fail (\%)~$\downarrow$ & Input (M)~$\downarrow$ & Output (M)~$\downarrow$ & \$/image~$\downarrow$ \\
        \midrule
        GPT-6 Astra & 8.78 & 9.62 & 9.36 & 8.66 & 7.03 & 9.45 & 7.97 & 9.50 & 9.43 & 0.00 & 282.72 & 5.47 & 2.098 \\
        GPT-6.1 Sol & 8.56 & 9.54 & 9.26 & 8.44 & 6.48 & 9.30 & 7.81 & 9.36 & 9.28 & 0.00 & 264.22 & 4.99 & 0.391 \\
        Gemini-3.8 Flash & 8.37 & 9.22 & 8.71 & 8.33 & 6.39 & 9.00 & 7.64 & 9.16 & 8.97 & 8.70 & 1114.43 & 19.98 & 0.707 \\
        GPT-5.6 Sol & 7.93 & 9.27 & 8.77 & 7.55 & 5.55 & 8.51 & 7.40 & 8.92 & 8.92 & 0.50 & 278.28 & 7.63 & 0.859 \\
        Doubao 2.1 Lite & 7.51 & 9.11 & 8.37 & 6.97 & 4.85 & 8.18 & 7.02 & 8.56 & 8.56 & 1.70 & 638.97 & 24.63 & 0.059 \\
        GPT-6 Luna & 7.40 & 9.25 & 8.50 & 6.76 & 4.31 & 7.95 & 7.14 & 8.60 & 8.68 & 0.00 & 548.97 & 7.56 & 0.040 \\
        DeepSeek-V4.1 Flash & 7.37 & 8.91 & 7.98 & 6.79 & 4.33 & 7.71 & 7.14 & 8.36 & 8.51 & 24.80 & 377.29 & 25.91 & 0.130 \\
        Kimi-K2.5 & 7.21 & 8.89 & 7.94 & 6.88 & 4.21 & 7.97 & 6.82 & 8.27 & 8.18 & 3.50 & 890.71 & 36.48 & 0.460 \\
        GLM-5.3 Flash & 7.04 & 8.55 & 7.95 & 6.57 & 4.19 & 7.54 & 6.70 & 8.15 & 8.21 & 4.60 & 112.68 & 5.96 & 0.011 \\
        Qwen3.8-flash & 7.01 & 8.63 & 7.60 & 5.90 & 4.31 & 7.26 & 6.77 & 8.13 & 8.20 & 27.60 & 271.13 & 9.97 & 0.035 \\
        \midrule
        Qwen Image 3.0 & 9.20 & 9.70 & 9.47 & 9.04 & 8.39 & 9.56 & 8.64 & 9.76 & 9.67 & --- & --- & --- & 0.030 \\
        Seedream 5.0 Flash & 9.01 & 9.61 & 9.36 & 8.84 & 7.91 & 9.32 & 8.61 & 9.62 & 9.59 & --- & --- & --- & 0.018 \\
        GPT Image 2 & 9.35 & 9.75 & 9.63 & 9.42 & 8.31 & 9.77 & 8.81 & 9.90 & 9.81 & --- & --- & --- & 0.038 \\
        \bottomrule
    \end{tabular*}
\end{table*}

\subsection{Harness comparison}

\label{sec:harness_comparison}
To isolate the effect of the harness from that of the backbone model, we compare DrawTrace against the official Codex harness~\cite{codex2025} on the same model endpoints. The Codex harness is paired with an expert-crafted skill specifying the same ``write $\rightarrow$ render $\rightarrow$ inspect $\rightarrow$ revise'' loop over SVG, HTML/CSS, and Canvas. Across four evaluated models (\cref{tab:harness_comparison}), DrawTrace improves overall scores by 0.7\%--1.8\% while cutting token consumption by 13.6\%--76.3\% relative to Codex. Notably, input tokens account for 95.8\%--99.3\% of these total savings. These quality gains concentrate in the editing tracks across three of the four models, reaching 1.3\%--3.1\% on Img-Edit and 4.5\%--7.2\% on Cont-Edit. Given these consistent improvements in both visual quality and token efficiency, we adopt DrawTrace as the default harness for all subsequent coding-agent evaluations.

\begin{table}[t]
    \caption{Overall score, editing scores, and token use for four models evaluated under Codex (C) and DrawTrace (D).}
    \label{tab:harness_comparison}
    \centering
    \footnotesize
    \setlength{\tabcolsep}{1.5pt}
    \begin{tabular*}{\linewidth}{@{\extracolsep{\fill}}l*{8}{c}@{}}
        \toprule
        Model & \multicolumn{2}{c}{Overall $\uparrow$} & \multicolumn{2}{c}{Img-Edit $\uparrow$} & \multicolumn{2}{c}{Cont-Edit $\uparrow$} & \multicolumn{2}{c}{Tokens (M) $\downarrow$} \\
        \midrule
         & C & D & C & D & C & D & C & D \\
        \midrule
        GPT-6 Astra & 8.66 & 8.78 & 8.55 & 8.66 & 6.56 & 7.03 & 504 & 288 \\
        GPT-6.1 Sol & 8.41 & 8.56 & 8.19 & 8.44 & 6.09 & 6.48 & 1137 & 269 \\
        GPT-5.6 Sol & 7.81 & 7.93 & 7.39 & 7.55 & 5.31 & 5.55 & 829 & 286 \\
        GPT-6 Luna & 7.35 & 7.40 & 6.71 & 6.76 & 4.34 & 4.31 & 645 & 557 \\
        \bottomrule
    \end{tabular*}
\end{table}

\subsection{Visual domains: where each paradigm leads}
\label{sec:visual_domains}

\begin{figure}[t]
    \centering
    \includegraphics[width=\linewidth]{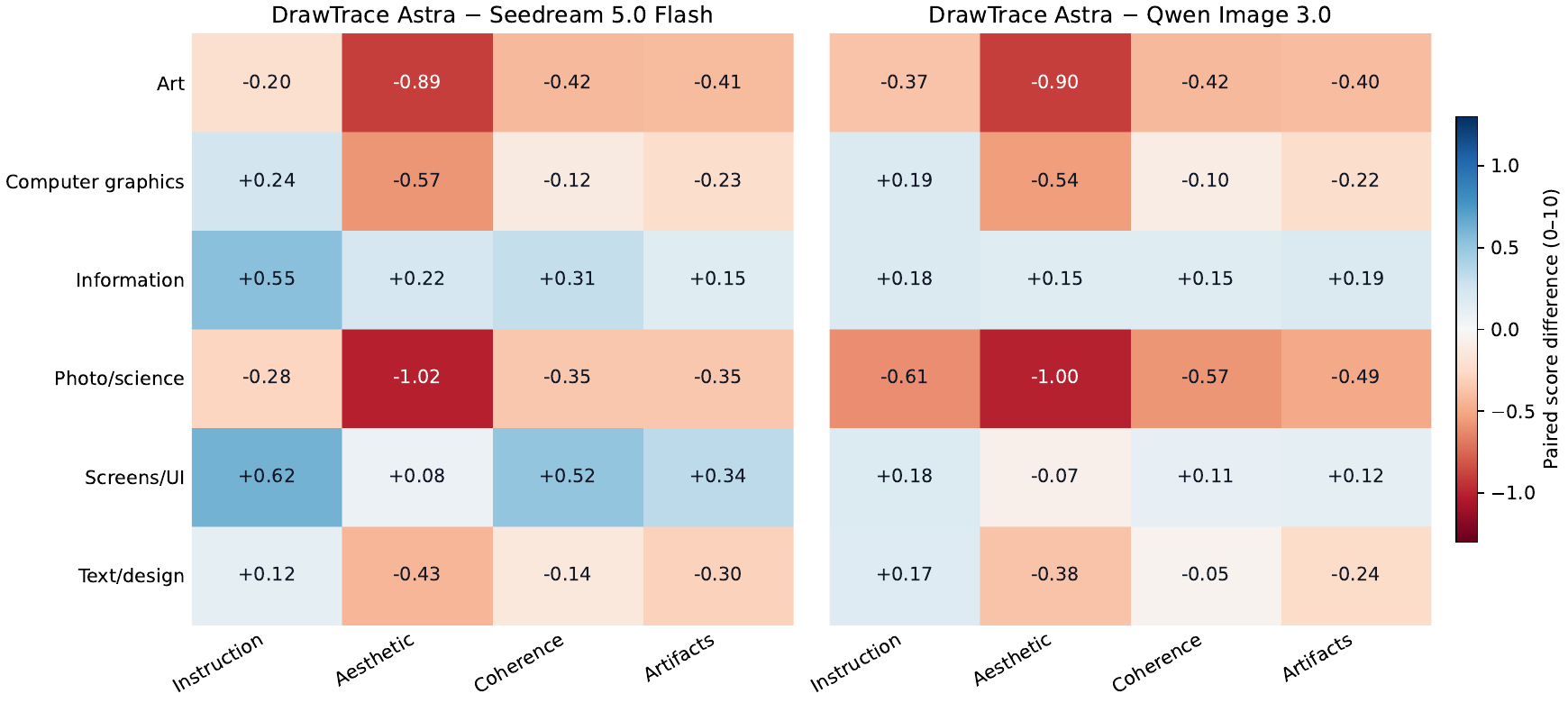}
    \caption{Mean paired differences in the four judge scores across six visual domains on single-turn cases. Each cell is computed as the score of DrawTrace with GPT-6 Astra minus that of the IGM named above the panel.}
    \label{fig:domain_dimension}
\end{figure}

With current drawing backends, a coding agent is limited not by understanding what an image should depict, but by translating that intent into an executable drawing program. To examine where each paradigm excels, we compare GPT-6 Astra under DrawTrace against Seedream 5.0 Flash and Qwen Image 3.0 on the single-turn tasks (\cref{fig:domain_dimension}). Relative to Seedream, Astra leads in instruction relevance on \emph{infographics} ($+0.55$) and \emph{software and screens} ($+0.62$), whereas it lags in aesthetic quality on \emph{art and illustration} ($-0.89$) and \emph{photo and scientific imaging} ($-1.02$). Astra exhibits nearly identical aesthetic deficits against Qwen Image 3.0 ($-0.90$ and $-1.00$), confirming that this pattern holds independently of the reference IGM.

Crucially, this deficit stems from visual appearance rather than semantic content. Across the full result, Astra's instruction relevance (9.45) falls squarely within the range of the three IGMs (9.32--9.77), whereas its aesthetic quality (7.97) remains below all three (8.61--8.81). The agent matches native IGMs in satisfying semantic specifications, while underperforming primarily in surface aesthetics.

We attribute this asymmetry to how different visual cues map onto code. In infographics and interfaces, layout, alignment, and text map directly onto explicit primitives (e.g., coordinates and typographic elements), which the agent can specify precisely and verify from the render. Material and style cues, by contrast, have no such direct counterpart. Current backends can express them only through explicit procedural constructs (e.g., noise textures, lighting filters, or per-pixel shading), requiring the agent to design and tune numerous interacting parameters. Translating visual specifications into code thus imposes an asymmetric bottleneck: direct and exact for structural layout, yet indirect and parameter-heavy for visual appearance.

\subsection{Editing: from a single turn to long horizons}
\label{sec:editing_horizons}

Editing exposes opposite weaknesses in the two paradigms: coding agents struggle to recover an editable program from pixels, whereas IGMs lack a state that persists across edits.

\vspace{-12pt}
\paragraph{Single-turn editing.}
Conditioning on a given source image penalizes coding agents far more severely than native IGMs. As shown in~\cref{tab:main_results}, both paradigms score lower on Img-Edit than on T2I; however, across dimension-averaged scores, IGMs decline by $5.26\%$ on average, whereas coding agents drop by $19.93\%$. This gap does not reflect a general deficit in image synthesis: on T2I, GPT-6 Astra scores $9.62$, matching the IGM range ($9.61$--$9.75$). Nor is this penalty confined to quality scores, as failures to deliver any image rise similarly when tasks start from a given image (\cref{sec:failures}). We trace this asymmetry to a representation mismatch at the editing input. Native IGMs operate directly within the pixel space of the source image. A coding agent, by contrast, lacks an underlying program for those pixels. It must therefore either reconstruct the scene in code (sacrificing fine visual detail) or embed the image as a static raster asset (restricting what code can modify). Recovering an editable program from raw pixels thus constitutes an initial bottleneck for coding agents that native IGMs bypass entirely.

\begin{figure}[t]
    \centering
    \includegraphics[width=\linewidth]{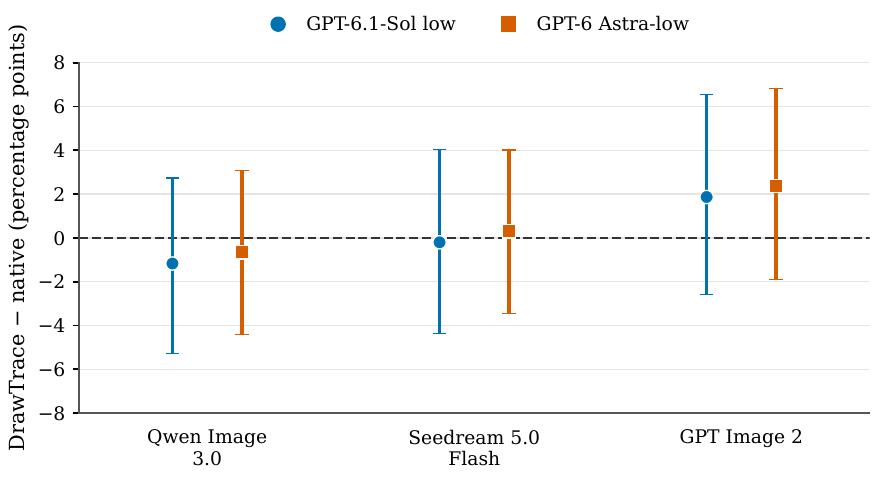}
    \caption{Differences in preservation pass rate on Cont-Edit, computed as DrawTrace minus each IGM in percentage points. Markers denote the two coding-agent configurations; error bars show 95\% case-bootstrap confidence intervals.}
    \label{fig:preservation_ci}
\end{figure}

\vspace{-12pt}
\paragraph{Continuous editing.}
Once an editable program is established, this ordering reverses: over extended chains, coding agents preserve prior content far more reliably than IGMs. On Cont-Edit, whose chains span only 2--5 edits, the two paradigms remain statistically indistinguishable. Comparing GPT-6 Astra and GPT-6.1 Sol under DrawTrace against the three IGMs, all six case-bootstrap~\cite{efron1993bootstrap} $95\%$ confidence intervals for paired differences in preservation pass rate include zero (\cref{fig:preservation_ci}).

To probe longer horizons, we test on EaselBench-M$^{*}$, an extended suite of 21 chains spanning 10--20 edits under the same scoring protocol (\cref{eq:gscore,tab:long_horizon}). At the individual-step level, GPT-6 Astra and GPT Image 2 are virtually tied in both per-step quality ($9.57$ vs.\ $9.56$) and first-edit pass rate ($95.2\%$ each). At the full-chain level, however, Astra completes $85.7\%$ of the chains, compared with $66.7\%$ for GPT Image 2 and $42.9\%$ for Seedream 5.0 Flash. This gap widens with chain length: on the six chains of 12--20 edits, Astra completes three, whereas neither IGM completes any. Because single-step performance is matched, this divergence stems from cross-turn error accumulation. A coding agent applies localized edits to a persistent program, leaving unmentioned content untouched. Native IGMs instead regenerate the entire image at every step, causing subtle deviations in unedited regions to compound until a later step fails the preservation check. Explicit program state thus enables coding agents to sustain long editing chains, providing a persistent structural anchor that pixel-space IGMs lack.

\begin{table}[t]
    \caption{Editing results on EaselBench-M$^{*}$. The ``10 edits'' report results for 15 chains with 10 edits each; the ``12--20 edits'' report results for six chains with 12--20 edits each. ``All'' denotes all 21 chains. Quality: per-step quality; Step-1: first-edit pass rate (\%); Full-chain: share of chains that pass every edit.}
    \label{tab:long_horizon}
    \centering
    \scriptsize
    \setlength{\tabcolsep}{1pt}
    \begin{tabular*}{\linewidth}{@{\extracolsep{\fill}}l*{8}{c}@{}}
        \toprule
        System & Quality~$\uparrow$ & Step-1~$\uparrow$ & \multicolumn{3}{c}{Full-chain (\%)~$\uparrow$} & \multicolumn{3}{c}{G-score~$\uparrow$} \\
        \midrule
         & & & All & 10 edits & 12--20 & All & 10 edits & 12--20 \\
        \midrule
        \begin{tabular}[c]{@{}l@{}}GPT-6 Astra\end{tabular} & 9.57 & 95.2 & 85.7 & 100.0 & 50.0 & 8.71 & 9.58 & 6.55 \\
        GPT Image 2 & 9.56 & 95.2 & 66.7 & 93.3 & 0.0 & 7.23 & 9.19 & 2.35 \\
        Seedream 5.0 Flash & 9.09 & 90.5 & 42.9 & 60.0 & 0.0 & 5.38 & 6.33 & 2.99 \\
        \bottomrule
    \end{tabular*}
\end{table}

\subsection{Failures: two capabilities behind one score}
\label{sec:failures}

Coding-agent performance depends on both the quality of delivered images and the ability to complete tasks within the execution budget. We characterize these two dimensions as C2V fidelity and P2C convergence, respectively. Across the benchmark, P2C convergence varies sharply: four agents fail on at most $0.50\%$ of tasks, whereas failure rates reach $24.80\%$ for DeepSeek-V4.1 Flash and $27.60\%$ for Qwen3.8-flash (\cref{tab:main_results}).

\begin{figure}[t]
    \centering
    \includegraphics[width=\linewidth]{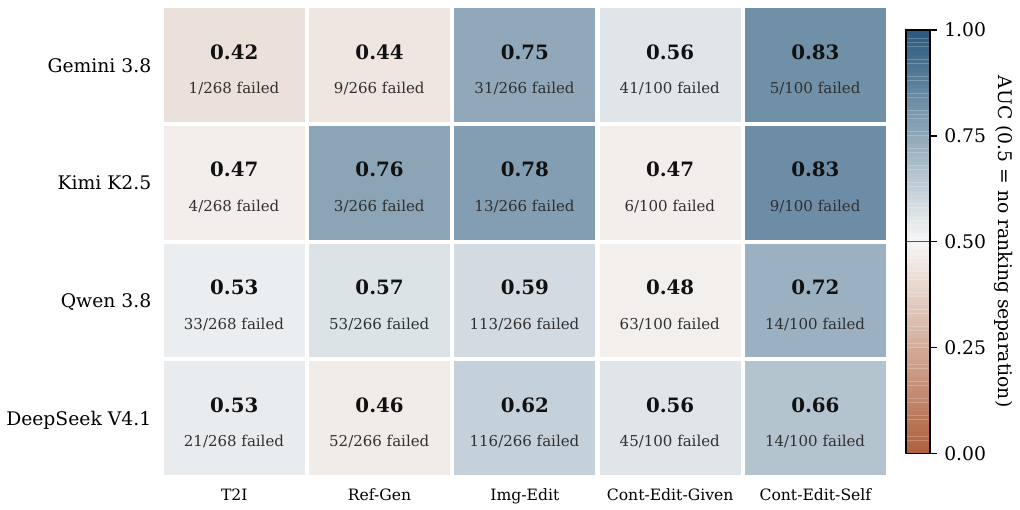}
    \caption{Failure analysis by coding agent and task track. Each cell displays an AUC (top) and the number of failed/evaluated tasks (bottom). Reference scores come from DrawTrace with GPT-6 Astra on the same tasks. AUC $> 0.5$ indicates that failed cases score lower; AUC $< 0.5$ indicates that failed cases score higher.}
    \label{fig:failure_quality}
\end{figure}

Delivery failures are substantially more frequent on tasks that start from a given image. For instance, Gemini-3.8 Flash fails on only $0.40\%$ of T2I tasks, compared with $11.70\%$ of Img-Edit tasks (\cref{fig:failure_quality}). According to Img-Edit, GPT-6 Astra tends to score lower on the tasks where the four analyzed agents fail than on those they complete (AUCs of $0.59$--$0.78$). This association makes failure rates critical for interpreting quality scores averaged solely over delivered outputs. In particular, Qwen3.8-flash averages $7.01$ across its delivered tasks, yet assigning zero to failed tasks lowers its overall mean to approximately $5.06$.A high score on delivered images thus shows C2V fidelity but not P2C convergence, and neither capability alone makes an agent usable.

\subsection{Cost and reasoning budget}
\label{sec:cost_reasoning}

\paragraph{Generation cost.}
The four highest-scoring coding agents incur \$0.39--\$2.10 per delivered image, exceeding the three native IGMs (\$0.018--\$0.038) by more than an order of magnitude (\cref{tab:main_results}). Conversely, matching IGM-level pricing entails a steep drop in quality: GLM-5.3 Flash (\$0.011) and Qwen3.8-flash (\$0.035) achieve overall scores of only $7.04$ and $7.01$, lagging well behind the IGMs ($9.01$--$9.35$). Taken together, this quality--cost trade-off showcases that current general-purpose coding agents consistently conduct more token costs compared to IGMs with insignificant improvement in image generation quality,  indicating that current coding agents fails to  supplant native IGMs in practice.

\begin{figure}[t]
    \centering
    \includegraphics[width=\linewidth]{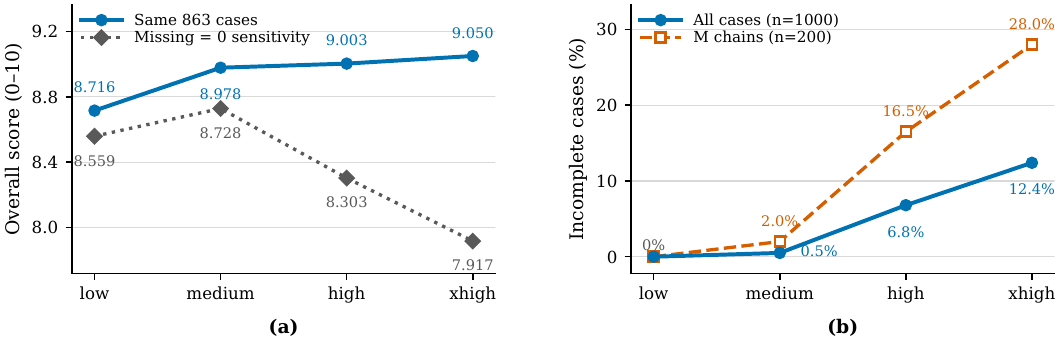}
    \caption{GPT-6.1 Sol across four reasoning-effort levels. (a) Overall scores on the 863 tasks delivered at every level and in a sensitivity analysis assigning zero to failed tasks. (b) Failure rates over all 1,000 tasks and over the 200 Cont-Edit chains.}
    \label{fig:reasoning_effort}
\end{figure}

\vspace{-12pt}
\paragraph{Reasoning budget.}
We further evaluate GPT-6.1 Sol across four reasoning-effort levels (\cref{fig:reasoning_effort}). On the 863 tasks completed across all four settings, the overall quality improves notably from $8.716$ (\texttt{low}) to $8.978$ (\texttt{medium}), before tapering off at $9.003$ (\texttt{high}) and $9.050$ (\texttt{xhigh}). Meanwhile, across the full benchmark, total token consumption more than triples from 269M to 846M, while the failure rate climbs from $0.0\%$ to $12.4\%$. Scaling reasoning effort beyond \texttt{medium} thus yields sharply diminishing returns in conditional quality, while incurring substantially higher token costs and execution failures.

\section{Conclusion}
\label{sec:conclusion}

We introduced EaselBench, a 1,000-task benchmark evaluating coding agents and native IGMs under one image-level protocol, and DrawTrace, a programmatic drawing harness that consistently outperforms Codex at substantially lower token cost. Benchmarking 10 MLLM agents against 3 IGMs reveals complementary, representation-driven trade-offs. Agents excel on infographics and interfaces where layout maps directly onto code, yet lag on art and photography where style and materiality resist procedural specification. Similarly, pixel-to-code recovery penalizes single-turn editing, whereas persistent program state enables the strongest agent to surpass IGMs over long chains. Moreover, quality scores must be weighed against execution failures, and top agents cost one to two orders of magnitude more per image. Coding agents thus cannot yet supplant native IGMs; instead, their complementary strengths point toward hybrid systems built on the common ground of EaselBench and DrawTrace.

\section*{LLM Usage Statement}
We used GPT-6.1 Sol to improve the grammar and clarity of portions of the manuscript. In our experiments, the proposed harness evaluated the MLLMs listed in Section 5. These models served as evaluation subjects; their responses were collected and assessed by the separate MLLM judge specified also in Section 5.

\onecolumn
\setcounter{page}{1}
\renewcommand{\thepage}{S\arabic{page}}
{\centering\Large
 \textbf{\thetitle}\par
 \vspace{0.5em}Supplementary Material\par
 \vspace{0.5em}}

\appendix

\newenvironment{supplementtable}{%
  \par\addvspace{8pt}\noindent
  \begin{minipage}{\linewidth}
  \centering
  \captionsetup{type=table,position=top}%
  \footnotesize
  \setlength{\tabcolsep}{1.5pt}%
}{%
  \end{minipage}\par\addvspace{8pt}%
}

\begin{multicols}{2}
\raggedcolumns


\section{EaselBench Construction Details}
\label{sec:supp_construction}

\noindent EaselBench was built through stratified sampling from established benchmarks (\cref{sec:supp_sources}), automated auditing, and expert human verification (\cref{sec:supp_audit}); \cref{sec:supp_chains} describes how the editing chains are constructed. \Cref{sec:supp_taxonomy} defines the task forms and visual domains used for stratification and for the breakdowns in \cref{sec:supp_analysis}.

\subsection{Task sources}
\label{sec:supp_sources}
We drew source tasks and visual assets from ten established benchmarks: ImagenWorld~\cite{imagenworld2026}, CMIGBench~\cite{cmigbench2024}, IMUG-Bench~\cite{imugbench2026}, EdiVal-Agent~\cite{edival2025}, MagicBrush~\cite{magicbrush2023}, ImgEdit-Bench~\cite{imgedit2025}, WEAVE~\cite{weave2025}, LME-Bench~\cite{lmebench2026}, Add \& Preserve~\cite{tailsteer2026}, and BizGenEval~\cite{bizgeneval2026}. 

To balance task types and visual content, we partitioned the raw pool into 36 strata, crossing six task forms with six visual domains (\cref{sec:supp_taxonomy}), and sampled candidates uniformly across the non-empty strata.


\subsection{Auditing pipeline and human review}
\label{sec:supp_audit}
Every sampled candidate passed through a two-stage MLLM audit, followed by expert review.

\paragraph{Stage 1: inspection and minimal revision.}
A primary MLLM (GPT-6.1 Sol) inspected each candidate's instruction, metadata, and input images against four criteria: the instruction is clear; it is faithful to the source task; its outcome can be judged from the output image alone; and the role of every input image (source to edit, or reference to follow) is well defined. Based on this inspection, each candidate received one of three outcomes:
\begin{itemize}
\item \emph{Discard}: corrupted, watermarked, or safety-sensitive samples;
\item \emph{Retain verbatim}: clean instances that met all four criteria;
\item \emph{Minimally revise}: ambiguous prompts, rewritten only as much as needed to resolve the ambiguity while preserving the original intent. Cases that could not be disambiguated reliably were discarded.
\end{itemize}

\paragraph{Stage 2: independent validation.}
A second, independent MLLM (Doubao 2.1 Pro) reviewed every revised prompt against its original and either accepted or rejected the revision.

\paragraph{Expert review.}
From the validated pool, we shortlisted 1,500 candidates, prioritizing quality and diversity. Five expert annotators then audited each shortlisted candidate individually, checking that it preserved the original intent and remained usable as a task. This review finalized the 1,000 tasks of EaselBench.

\subsection{Task forms and visual domains}
\label{sec:supp_taxonomy}
\paragraph{Task forms.}
The four tracks of \cref{sec:easelbench} yield six task forms for stratification: T2I; Ref-Gen; two Img-Edit forms, which edit $I_{\text{src}}$ either without or with reference images $\mathcal{I}_{\text{ref}}$; and two Cont-Edit forms, Cont-Edit-Given and Cont-Edit-Self, which differ in how the initial image $I_0$ is obtained (\cref{sec:supp_chains}). For analysis, we further split Ref-Gen by the number of references (single or multiple) and Img-Edit with references into single- and multi-reference editing, giving the task types shown in \cref{fig:framework_overview}(b).

\paragraph{Visual domains.}
All tasks span six visual domains: art and illustration, computer graphics, infographics, photo and scientific imaging, software and screens, and text and typography. \emph{Art and illustration} covers traditional and digital art, stylized imagery, and collage, while \emph{Photo and scientific imaging} encompasses photography, microscopy, astronomical imagery, and medical scans. \emph{Computer graphics} includes 3D and CAD renders, game assets, visual effects, and computer-vision overlays, whereas \emph{Software and screens} covers websites, application and game interfaces, receipts, and QR-code designs. Finally, \emph{Infographics} spans charts, diagrams, maps, icons, visual instructions, and information-oriented UI mockups, and \emph{Text and typography} covers lettering-led graphics such as typographic layouts, branding, posters, comics, and memes.

\subsection{Construction of Cont-Edit chains}
\label{sec:supp_chains}
Each Cont-Edit chain consists of $T \in [2, 5]$ sequential editing instructions. A Cont-Edit-Given chain starts from a provided image $I_0$; a Cont-Edit-Self chain starts from an initial generation instruction, so every system edits an $I_0$ it generated itself. The two forms contribute 100 chains each. At turn $t$, a system edits its own previous output $I_{t-1}$: it must carry out the current instruction while leaving unmentioned content unchanged and keeping earlier edits that still apply. The chains cover sequential object edits, constraints that persist across turns, and version backtracking, where a turn undoes an earlier edit or returns to an earlier result (\cref{fig:easelbench_overview}(d)).

\section{Evaluation Protocol}
\label{sec:supp_eval}

\subsection{Judge configuration}
\label{sec:supp_judge}

We use Qwen3.7-Plus (API identifier \texttt{qwen3.7-plus}) under the frozen protocol: temperature~0, thinking disabled, JSON output.
Instruction relevance, content coherence, aesthetic quality and artifact scores follow the base rubric and Cont-Edit adds a dedicated preservation prompt (\cref{sec:supp_rubric}).
Every response must be a JSON object containing integer scores in $[0,10]$ and textual evidence.
Malformed responses are recorded as missing rather than imputed.
The auxiliary aesthetic and preservation passes use bounded retries and keep the first valid response; unresolved failures are excluded from aggregation.

Every request contains the task instruction and the current output image, which is placed last and is the only image scored.
T2I sends no other image; Ref-Gen adds the reference images $I_{\mathrm{ref}}$; Img-Edit adds the source $I_{\mathrm{src}}$ and any additional references.
At Cont-Edit turn~$t$, the judge also receives $I_0,I_1,\ldots,I_{t-1}$, the chronological instruction history, and the references introduced in earlier turns.
Earlier instructions remain in force unless explicitly superseded, and earlier outputs serve as context rather than ground-truth targets.
The preservation pass reuses this image set, with $I_{t-1}$ as the primary comparison image.

All images are submitted at their stored resolutions with \texttt{image\_detail=auto}.

\subsection{Gate threshold of the G-score}
\label{sec:supp_gate}
The gate threshold in \cref{eq:gscore} is not tuned on evaluation results; it is fixed by the semantics of the rubric anchors. In both the instruction-relevance and content-preservation rubrics (\cref{sec:supp_rubric}), the transition from 7 to 6 marks a qualitative change rather than a difference in degree. A score of 7 certifies that the requirement of the turn is met: the main objective is satisfied, or the main subjects, identity, composition, and all prior edits remain intact, with only minor or limited deviations. The preservation rubric explicitly designates 7 as the lowest passing level. A score of 6 is the first level that records a substantive violation: an important requirement is wrong or missing, a salient unrelated element is altered, or a prior edit is weakened.

This boundary aligns with the failure-propagation rationale of the G-score. Because each turn edits the previous output, a substantive violation at turn $t$ is inherited by every subsequent turn, and later edits are applied to a corrupted state. A turn scored 7 may contain minor imperfections, but it still provides a valid state on which subsequent edits can build. We therefore truncate credit at the first turn that falls below 7 on either gate. LME-Bench~\cite{lmebench2026} likewise counts a turn as successful only when both its instruction-following and consistency scores are at least 7, whereas MTEdit~\cite{mtedit2026} adopts a more lenient cutoff of 6.

\subsection{Human validation of the judge}
\label{sec:supp_human}

\paragraph{Setup.}
We sampled 100 cases stratified by track, evaluation paradigm
(coding agent and IGM), and domain. Three annotators independently
scored each case using the rubrics in \cref{sec:supp_rubric}, without
access to system identities or judge scores.

\paragraph{Agreement protocol.}
For each rubric dimension, we used a three-fold leave-one-rater-out
comparison. In each fold, the mean score of the two non-held-out
annotators served as the reference for each case. We compared both
the held-out annotator and the judge against this reference using
Spearman's rank correlation, and averaged it across the three folds.

\paragraph{Results.}
\Cref{tab:supp_human} shows that the judge agrees with humans about
as well as humans agree with each other. Overall, judge--human
correlation ($\rho = 0.64$) is on par with human--human correlation
($\rho = 0.63$). The judge matches or exceeds human--human agreement
on aesthetic quality, content coherence, and artifact control.
Instruction relevance and preservation are the only dimensions where
it falls short ($0.64$ vs.\ $0.70$ and $0.71$ vs.\ $0.73$).
The judge's overall bias is small ($-0.1$ on the 0--10 scale).

\begin{supplementtable}
\caption{\textbf{Judge--human agreement on the 100-case stratified
human-annotation subset.} Spearman's $\rho$ and signed bias are
averaged over three leave-one-rater-out folds; $\pm$ gives the
standard deviation across folds. Bias is the judge score minus the
human reference score on the 0--10 scale. Overall averages the five
dimensions.}
\label{tab:supp_human}
\begin{tabular*}{\linewidth}{@{\extracolsep{\fill}}cccc@{}}
\toprule
\multirow{2}{*}[-2.4pt]{Dimension} & Human--Human & \multicolumn{2}{c}{Judge--Human} \\
\cmidrule(lr){2-2}\cmidrule(lr){3-4}
 & Spearman $\rho$ & Spearman $\rho$ & Bias \\
\midrule
Instruction relevance & $0.70 \pm 0.04$ & $0.64 \pm 0.02$ & $-0.3 \pm 0.1$ \\
Aesthetic quality     & $0.55 \pm 0.03$ & $0.59 \pm 0.04$ & $-0.1 \pm 0.2$ \\
Content coherence     & $0.56 \pm 0.05$ & $0.60 \pm 0.04$ & $-0.5 \pm 0.2$ \\
Artifact control      & $0.59 \pm 0.05$ & $0.67 \pm 0.04$ & $+0.4 \pm 0.3$ \\
Preservation          & $0.73 \pm 0.02$ & $0.71 \pm 0.03$ & $-0.1 \pm 0.1$ \\
\midrule
Overall               & $0.63 \pm 0.04$ & $0.64 \pm 0.03$ & $-0.1 \pm 0.2$ \\
\bottomrule
\end{tabular*}
\end{supplementtable}

\end{multicols}
\newpage
\section{More Experimental Analysis}
\label{sec:supp_analysis}

\begin{supplementtable}
\caption{\textbf{Domain-wise performance across the three single-turn tracks.}
Each entry reports the mean $\pm$ population standard deviation and the scored count ($n$) in parentheses.
Bold marks the highest displayed mean within each track and domain, including ties.
}
\label{tab:supp_domain_results}
\renewcommand{\arraystretch}{0.93}
\begin{tabular*}{\linewidth}{@{\extracolsep{\fill}}ccccccc@{}}
\toprule
Model & \makecell{Art and\\illustration} & \makecell{Computer\\graphics} & Infographics &
\makecell{Photo and\\scientific imaging} & \makecell{Software\\and screens} & \makecell{Text and\\typography} \\
\midrule
\multicolumn{7}{c}{\textbf{Text-to-Image Generation}} \\
\midrule
GPT-6 Astra & 9.59\textpm{}0.46 (45) & 9.56\textpm{}0.47 (45) & 9.82\textpm{}0.11 (44) & 9.42\textpm{}0.66 (45) & 9.69\textpm{}0.25 (45) & 9.65\textpm{}0.22 (44) \\
GPT-6.1 Sol & 9.51\textpm{}0.72 (45) & 9.53\textpm{}0.50 (45) & 9.81\textpm{}0.14 (44) & 9.12\textpm{}1.25 (45) & 9.68\textpm{}0.25 (45) & 9.58\textpm{}0.27 (44) \\
Gemini-3.8 Flash & 8.89\textpm{}1.39 (45) & 9.24\textpm{}1.05 (45) & 9.73\textpm{}0.23 (44) & 8.76\textpm{}1.51 (45) & 9.57\textpm{}0.37 (44) & 9.18\textpm{}1.17 (44) \\
GPT-5.6 Sol & 9.23\textpm{}0.93 (45) & 9.33\textpm{}0.76 (45) & 9.59\textpm{}0.48 (44) & 8.62\textpm{}1.49 (44) & 9.52\textpm{}0.42 (44) & 9.29\textpm{}0.68 (44) \\
Doubao 2.1 Lite & 8.76\textpm{}1.21 (45) & 9.15\textpm{}1.24 (45) & 9.71\textpm{}0.20 (43) & 8.62\textpm{}1.33 (45) & 9.48\textpm{}0.50 (44) & 8.98\textpm{}1.14 (44) \\
GPT-6 Luna & 9.01\textpm{}1.21 (45) & 9.19\textpm{}1.28 (45) & 9.87\textpm{}0.30 (44) & 8.75\textpm{}1.32 (45) & 9.56\textpm{}0.63 (45) & 9.12\textpm{}1.09 (44) \\
DeepSeek-V4.1 Flash & 8.99\textpm{}1.09 (45) & 9.43\textpm{}0.99 (42) & 9.62\textpm{}0.74 (38) & 8.40\textpm{}1.69 (44) & 8.99\textpm{}1.87 (40) & 8.01\textpm{}2.34 (38) \\
Kimi-K2.5 & 8.83\textpm{}1.02 (43) & 8.95\textpm{}1.49 (45) & 9.51\textpm{}0.69 (42) & 8.39\textpm{}1.72 (45) & 9.23\textpm{}0.84 (45) & 8.48\textpm{}1.55 (44) \\
GLM-5.3 Flash & 8.40\textpm{}1.65 (45) & 8.82\textpm{}1.45 (45) & 9.10\textpm{}1.24 (43) & 8.27\textpm{}1.88 (45) & 8.42\textpm{}2.06 (42) & 8.31\textpm{}1.59 (44) \\
Qwen3.8-flash & 9.08\textpm{}1.23 (41) & 8.23\textpm{}2.11 (42) & 9.32\textpm{}1.59 (41) & 7.87\textpm{}2.48 (41) & 9.18\textpm{}1.28 (34) & 8.15\textpm{}2.05 (36) \\
Qwen Image 3.0 & 9.74\textpm{}0.13 (45) & 9.49\textpm{}0.73 (45) & 9.71\textpm{}0.21 (44) & 9.81\textpm{}0.13 (45) & 9.71\textpm{}0.16 (45) & 9.73\textpm{}0.22 (44) \\
Seedream 5.0 Flash & 9.64\textpm{}0.50 (45) & 9.43\textpm{}0.64 (45) & 9.47\textpm{}0.74 (44) & 9.80\textpm{}0.31 (45) & 9.67\textpm{}0.31 (45) & 9.66\textpm{}0.66 (44) \\
GPT Image 2 & {\bfseries 9.78\textpm{}0.36} (45) & 9.56\textpm{}0.54 (45) & 9.77\textpm{}0.07 (44) & {\bfseries 9.83\textpm{}0.14} (45) & 9.76\textpm{}0.10 (45) & {\bfseries 9.80\textpm{}0.24} (44) \\
GPT-6.1 Sol (medium) & 9.56\textpm{}0.53 (45) & 9.50\textpm{}0.55 (45) & 9.84\textpm{}0.12 (44) & 9.22\textpm{}1.12 (44) & 9.72\textpm{}0.22 (45) & 9.66\textpm{}0.18 (44) \\
GPT-6.1 Sol (high) & 9.65\textpm{}0.46 (44) & 9.59\textpm{}0.35 (44) & 9.86\textpm{}0.12 (44) & 9.54\textpm{}0.74 (41) & 9.73\textpm{}0.20 (44) & 9.61\textpm{}0.33 (44) \\
GPT-6.1 Sol (xhigh) & 9.62\textpm{}0.39 (44) & {\bfseries 9.61\textpm{}0.35} (43) & {\bfseries 9.88\textpm{}0.12} (42) & 9.55\textpm{}0.53 (39) & {\bfseries 9.77\textpm{}0.15} (44) & 9.65\textpm{}0.23 (44) \\
\midrule
\multicolumn{7}{c}{\textbf{Reference-guided Generation}} \\
\midrule
GPT-6 Astra & 9.26\textpm{}0.90 (45) & 9.40\textpm{}0.58 (44) & 9.68\textpm{}0.27 (45) & 8.69\textpm{}1.31 (44) & {\bfseries 9.66\textpm{}0.21} (45) & 9.44\textpm{}0.79 (43) \\
GPT-6.1 Sol & 9.24\textpm{}0.96 (45) & 9.28\textpm{}0.76 (44) & 9.72\textpm{}0.19 (45) & 8.28\textpm{}1.66 (44) & 9.64\textpm{}0.23 (45) & 9.35\textpm{}0.78 (43) \\
Gemini-3.8 Flash & 8.25\textpm{}1.97 (43) & 8.73\textpm{}1.32 (44) & 9.54\textpm{}0.81 (42) & 7.47\textpm{}2.75 (43) & 9.26\textpm{}0.95 (43) & 9.01\textpm{}1.20 (42) \\
GPT-5.6 Sol & 8.20\textpm{}1.45 (45) & 8.67\textpm{}1.41 (43) & 9.48\textpm{}0.68 (44) & 7.91\textpm{}1.73 (44) & 9.22\textpm{}0.83 (45) & 9.13\textpm{}1.09 (43) \\
Doubao 2.1 Lite & 7.72\textpm{}1.71 (45) & 7.99\textpm{}1.60 (43) & 9.38\textpm{}1.15 (45) & 7.53\textpm{}1.89 (44) & 8.96\textpm{}1.33 (45) & 8.62\textpm{}1.63 (43) \\
GPT-6 Luna & 7.56\textpm{}2.14 (45) & 8.46\textpm{}1.55 (44) & 9.47\textpm{}1.01 (45) & 7.35\textpm{}2.16 (44) & 9.16\textpm{}1.05 (45) & 8.97\textpm{}1.22 (43) \\
DeepSeek-V4.1 Flash & 7.71\textpm{}2.15 (39) & 7.20\textpm{}3.33 (34) & 9.26\textpm{}1.29 (37) & 6.79\textpm{}3.01 (35) & 8.96\textpm{}1.69 (34) & 7.94\textpm{}2.43 (35) \\
Kimi-K2.5 & 7.12\textpm{}2.03 (45) & 7.51\textpm{}2.32 (44) & 9.14\textpm{}1.14 (45) & 6.90\textpm{}2.52 (43) & 8.75\textpm{}1.98 (45) & 8.21\textpm{}1.58 (41) \\
GLM-5.3 Flash & 7.34\textpm{}1.96 (43) & 8.01\textpm{}1.77 (42) & 8.98\textpm{}1.42 (42) & 6.82\textpm{}2.14 (44) & 8.52\textpm{}1.87 (44) & 8.07\textpm{}1.63 (42) \\
Qwen3.8-flash & 7.61\textpm{}2.13 (35) & 7.47\textpm{}2.36 (34) & 8.41\textpm{}2.24 (35) & 6.43\textpm{}2.31 (33) & 7.97\textpm{}2.24 (38) & 7.58\textpm{}2.38 (38) \\
Qwen Image 3.0 & 9.63\textpm{}0.39 (45) & 9.47\textpm{}0.64 (44) & 9.38\textpm{}1.05 (45) & {\bfseries 9.55\textpm{}0.46} (44) & 9.45\textpm{}0.69 (45) & 9.35\textpm{}0.76 (43) \\
Seedream 5.0 Flash & 9.62\textpm{}0.34 (45) & 9.51\textpm{}0.52 (43) & 9.17\textpm{}0.81 (45) & 9.39\textpm{}0.65 (44) & 9.25\textpm{}0.69 (45) & 9.23\textpm{}0.74 (43) \\
GPT Image 2 & {\bfseries 9.71\textpm{}0.17} (45) & {\bfseries 9.68\textpm{}0.20} (44) & 9.69\textpm{}0.17 (45) & 9.51\textpm{}0.76 (44) & 9.61\textpm{}0.53 (45) & {\bfseries 9.58\textpm{}0.41} (43) \\
GPT-6.1 Sol (medium) & 9.15\textpm{}1.13 (45) & 9.19\textpm{}1.05 (44) & 9.72\textpm{}0.12 (45) & 8.60\textpm{}1.45 (44) & 9.43\textpm{}0.92 (45) & 9.45\textpm{}0.62 (43) \\
GPT-6.1 Sol (high) & 9.28\textpm{}0.73 (45) & 9.33\textpm{}0.88 (43) & {\bfseries 9.75\textpm{}0.10} (41) & 8.91\textpm{}1.17 (37) & 9.49\textpm{}0.64 (44) & 9.32\textpm{}0.91 (43) \\
GPT-6.1 Sol (xhigh) & 9.33\textpm{}0.72 (45) & 9.46\textpm{}0.60 (40) & 9.74\textpm{}0.22 (41) & 9.08\textpm{}0.95 (30) & 9.55\textpm{}0.48 (44) & 9.46\textpm{}0.62 (41) \\
\midrule
\multicolumn{7}{c}{\textbf{Given-Image Editing}} \\
\midrule
GPT-6 Astra & 8.10\textpm{}1.33 (45) & 8.68\textpm{}1.28 (44) & 9.14\textpm{}1.03 (44) & 8.35\textpm{}1.47 (44) & 9.16\textpm{}0.94 (45) & 8.54\textpm{}1.36 (44) \\
GPT-6.1 Sol & 7.80\textpm{}1.57 (45) & 8.24\textpm{}1.56 (44) & 9.11\textpm{}0.95 (44) & 8.10\textpm{}1.66 (44) & 9.06\textpm{}1.08 (45) & 8.32\textpm{}1.63 (44) \\
Gemini-3.8 Flash & 7.74\textpm{}1.62 (35) & 7.93\textpm{}1.91 (39) & 9.06\textpm{}1.04 (44) & 7.63\textpm{}2.21 (36) & 9.00\textpm{}1.20 (44) & 8.30\textpm{}1.65 (37) \\
GPT-5.6 Sol & 6.50\textpm{}2.08 (45) & 7.40\textpm{}2.17 (44) & 8.82\textpm{}1.40 (44) & 6.36\textpm{}2.84 (44) & 8.71\textpm{}1.57 (44) & 7.51\textpm{}1.87 (44) \\
Doubao 2.1 Lite & 5.83\textpm{}2.08 (45) & 6.72\textpm{}2.22 (44) & 7.89\textpm{}2.09 (42) & 6.40\textpm{}2.32 (43) & 8.09\textpm{}2.02 (43) & 6.96\textpm{}2.43 (40) \\
GPT-6 Luna & 5.67\textpm{}2.35 (45) & 6.47\textpm{}2.43 (44) & 8.10\textpm{}1.57 (44) & 6.07\textpm{}2.61 (44) & 7.85\textpm{}2.19 (45) & 6.38\textpm{}2.22 (44) \\
DeepSeek-V4.1 Flash & 5.74\textpm{}2.93 (23) & 6.60\textpm{}2.90 (28) & 7.69\textpm{}1.98 (28) & 7.32\textpm{}2.66 (24) & 7.56\textpm{}2.64 (28) & 5.22\textpm{}3.17 (19) \\
Kimi-K2.5 & 6.00\textpm{}2.17 (43) & 6.77\textpm{}2.36 (43) & 7.93\textpm{}1.95 (44) & 5.97\textpm{}2.57 (39) & 8.10\textpm{}1.94 (44) & 6.28\textpm{}2.28 (40) \\
GLM-5.3 Flash & 5.54\textpm{}2.05 (39) & 6.53\textpm{}2.19 (44) & 7.35\textpm{}1.99 (43) & 6.12\textpm{}2.59 (41) & 7.56\textpm{}2.29 (44) & 6.12\textpm{}2.07 (40) \\
Qwen3.8-flash & 5.38\textpm{}2.59 (25) & 6.22\textpm{}3.19 (27) & 6.31\textpm{}2.66 (27) & 5.34\textpm{}3.13 (25) & 6.57\textpm{}2.81 (31) & 5.10\textpm{}3.01 (18) \\
Qwen Image 3.0 & 9.24\textpm{}0.64 (45) & 9.21\textpm{}0.84 (44) & 9.03\textpm{}1.27 (44) & 9.05\textpm{}1.21 (44) & 9.03\textpm{}0.97 (45) & 8.65\textpm{}1.38 (44) \\
Seedream 5.0 Flash & 9.05\textpm{}1.12 (45) & 9.24\textpm{}0.84 (44) & 9.06\textpm{}1.12 (44) & 8.67\textpm{}1.38 (42) & 8.18\textpm{}1.87 (45) & 8.81\textpm{}1.53 (44) \\
GPT Image 2 & {\bfseries 9.48\textpm{}0.49} (45) & {\bfseries 9.43\textpm{}0.81} (44) & {\bfseries 9.60\textpm{}0.25} (44) & {\bfseries 9.34\textpm{}0.68} (44) & {\bfseries 9.34\textpm{}1.05} (45) & {\bfseries 9.36\textpm{}0.70} (44) \\
GPT-6.1 Sol (medium) & 8.09\textpm{}1.41 (45) & 8.60\textpm{}1.43 (44) & 9.19\textpm{}0.95 (44) & 8.20\textpm{}1.64 (44) & 9.13\textpm{}1.07 (45) & 8.53\textpm{}1.39 (44) \\
GPT-6.1 Sol (high) & 8.09\textpm{}1.49 (42) & 8.82\textpm{}1.00 (42) & 9.05\textpm{}1.15 (43) & 8.50\textpm{}1.48 (37) & 9.21\textpm{}0.77 (45) & 8.86\textpm{}1.09 (42) \\
GPT-6.1 Sol (xhigh) & 8.44\textpm{}1.41 (35) & 8.78\textpm{}1.13 (40) & 9.27\textpm{}1.00 (43) & 8.84\textpm{}1.42 (32) & 9.23\textpm{}0.67 (44) & 8.80\textpm{}1.21 (41) \\
\bottomrule
\end{tabular*}
\end{supplementtable}

\begin{multicols}{2}
\raggedcolumns
This section breaks down the results of \cref{sec:experiments} by visual domain, starting condition, editing capability, track, and reasoning effort, following the order of the four findings in the main text. All tables score delivered outputs as in \cref{tab:main_results} and report delivery failures separately.

\subsection{Visual domains}
\label{sec:supp_domain_results}
The domain pattern of \cref{sec:visual_domains} holds in every single-turn track and across most coding agents (\cref{tab:supp_domain_results}). Relative to Seedream 5.0 Flash, GPT-6 Astra leads on infographics and on software and screens in T2I, Ref-Gen, and Img-Edit (by $+0.02$ to $+0.98$), and trails on art and illustration and on photo and scientific imaging in all three tracks (by $-0.05$ to $-0.95$). The split is not specific to Astra: eight of the ten agents outscore Seedream on T2I infographics and seven on Ref-Gen infographics, whereas no agent outscores it on art or photographic content in any single-turn track. Because the advantage follows the domain rather than the agent, it reflects how each kind of content maps onto code. Domains built from layout, text, and interface elements translate directly into drawing programs, whereas domains defined by material and style do not.

\subsection{Editing: starting condition and capabilities}
\label{sec:supp_contedit}

\begin{supplementtable}
\caption{\textbf{Cont-Edit by starting condition.}
Rel., Aes., Coh., Art., and Pres. denote instruction relevance, aesthetic quality, content coherence, artifact control, and content preservation. Each metric is on a 0--10 scale and is averaged first over edits within each chain and then across chains.}
\label{tab:supp-contedit-start}
\begin{tabular*}{\linewidth}{@{\extracolsep{\fill}}cccccccc@{}}
\toprule
System              & G-score & Rel. & Aes. & Coh. & Art. & Pres. & Fail (\%) \\
\midrule
\multicolumn{8}{c}{\textbf{Given start}} \\
\midrule
GPT-6 Astra         & 5.72 & 9.18 & 6.76 & 8.40 & 8.39 & 9.60 & 0.00 \\
GPT-6.1 Sol         & 4.67 & 8.86 & 6.42 & 7.95 & 7.90 & 9.51 & 0.00 \\
Gemini-3.8 Flash    & 5.06 & 8.71 & 6.20 & 7.82 & 7.79 & 9.40 & 41.00 \\
GPT-5.6 Sol         & 3.05 & 7.92 & 5.83 & 7.45 & 7.73 & 8.99 & 0.00 \\
Doubao 2.1 Lite     & 2.08 & 7.41 & 5.50 & 6.86 & 6.74 & 8.53 & 5.00 \\
GPT-6 Luna          & 1.49 & 6.83 & 5.36 & 6.58 & 7.09 & 8.51 & 0.00 \\
DeepSeek-V4.1 Flash & 1.15 & 5.48 & 5.10 & 6.36 & 6.45 & 7.32 & 45.00 \\
Kimi-K2.5           & 1.41 & 6.85 & 5.02 & 6.37 & 6.11 & 8.34 & 6.00 \\
GLM-5.3 Flash       & 1.46 & 6.86 & 5.16 & 6.57 & 6.67 & 8.31 & 18.00 \\
Qwen3.8-flash       & 1.26 & 5.56 & 5.31 & 7.07 & 7.32 & 8.57 & 63.00 \\
Qwen Image 3.0      & 8.24 & 9.62 & 8.47 & 9.78 & 9.44 & 9.70 & 0.00 \\
Seedream 5.0 Flash  & 7.89 & 9.45 & 8.60 & 9.76 & 9.34 & 9.67 & 0.00 \\
GPT Image 2         & 8.24 & 9.64 & 8.68 & 9.89 & 9.52 & 9.57 & 0.00 \\
\midrule
\multicolumn{8}{c}{\textbf{Generated start}} \\
\midrule
GPT-6 Astra         & 8.33 & 9.76 & 7.43 & 9.79 & 9.83 & 9.84 & 0.00 \\
GPT-6.1 Sol         & 8.30 & 9.73 & 7.37 & 9.76 & 9.82 & 9.83 & 0.00 \\
Gemini-3.8 Flash    & 7.21 & 9.45 & 7.14 & 9.49 & 9.54 & 9.57 & 5.00 \\
GPT-5.6 Sol         & 8.05 & 9.60 & 7.64 & 9.70 & 9.80 & 9.72 & 0.00 \\
Doubao 2.1 Lite     & 7.47 & 9.57 & 7.37 & 9.65 & 9.69 & 9.68 & 0.00 \\
GPT-6 Luna          & 7.13 & 9.37 & 7.72 & 9.60 & 9.75 & 9.70 & 0.00 \\
DeepSeek-V4.1 Flash & 6.37 & 8.65 & 7.15 & 9.06 & 9.11 & 9.10 & 14.00 \\
Kimi-K2.5           & 7.11 & 9.33 & 7.15 & 9.44 & 9.55 & 9.55 & 9.00 \\
GLM-5.3 Flash       & 6.44 & 9.19 & 7.33 & 9.34 & 9.51 & 9.52 & 0.00 \\
Qwen3.8-flash       & 5.62 & 8.61 & 7.07 & 8.87 & 9.00 & 9.19 & 14.00 \\
Qwen Image 3.0      & 8.53 & 9.76 & 8.74 & 9.89 & 9.80 & 9.54 & 0.00 \\
Seedream 5.0 Flash  & 7.93 & 9.54 & 8.83 & 9.80 & 9.68 & 9.66 & 0.00 \\
GPT Image 2         & 8.38 & 9.65 & 8.60 & 9.93 & 9.78 & 9.58 & 0.00 \\
\bottomrule
\end{tabular*}
\end{supplementtable}

\paragraph{Starting condition.}
The difficulty of recovering an editable program from pixels (\cref{sec:editing_horizons}) reappears within Cont-Edit, whose chains start either from a given image or from an image the system generated itself (\cref{tab:supp-contedit-start}). Every coding agent scores far higher from its own image, with G-score gains of $+2.15$ to $+5.70$; GPT-6 Astra rises from 5.72 to 8.33. The IGMs barely change between the two conditions ($+0.04$ to $+0.29$), so the two chain sets pose comparable difficulty and the gap is specific to code-based editing. From a generated start, Astra (8.33) and GPT-6.1 Sol (8.30) exceed Seedream 5.0 Flash (7.93) and approach GPT Image 2 (8.38) and Qwen Image 3.0 (8.53); from a given start, every agent stays below all three IGMs. For the strongest agents, the given start costs content coherence and artifact control the most (Astra: $1.39$ and $1.44$ lower, against $0.58$ for instruction relevance). We attribute this gap to the editing input. When a chain starts from the agent's own drawing, the program behind $I_0$ is already in its workspace; a given image must first be redrawn or embedded as a raster asset, which degrades coherence and introduces artifacts. Once a program exists, coding agents edit on par with IGMs.

\paragraph{Capability tags.}
\Cref{tab:supp_contedit_capability} reports 12 distinct chain subsets from 15 benchmark tags; history preservation covers all 200 chains, reproducing the Cont-Edit G-score in \cref{tab:main_results}. The tags show where explicit program state helps. On counting or quantity edits (24 chains), five agents score 9.32--9.62, above all three IGMs (8.19--8.55): a count is a variable in the program, whereas an IGM must re-render the right number of objects at every step. Natural-image editing (64 chains), the tag closest to the given-start setting, favors the IGMs (8.63--9.02 against 7.33 for Astra).

\subsection{Delivery failures by track}
\label{sec:supp_failures}
Delivery failures follow the same input asymmetry (\cref{tab:supp_delivery_failures}). All six agents with an overall failure rate above 1\% fail more often on Img-Edit than on T2I, for example Gemini-3.8 Flash at 0.37\% versus 11.65\% and DeepSeek-V4.1 Flash at 7.84\% versus 43.61\%. Within Cont-Edit, five of these six fail more often from a given start than from a generated one (Gemini-3.8 Flash: 41\% versus 5\%; Qwen3.8-flash: 63\% versus 14\%). Tasks that require recovering a program from pixels are thus where agents both score lower and most often exhaust the budget, so editing scores averaged over delivered outputs rest on a reduced task set; DeepSeek-V4.1 Flash's Img-Edit score of 6.79 covers only 150 of 266 tasks. Reading quality without failure rates would hide exactly the weakness that the C2V--P2C distinction in \cref{sec:failures} is meant to expose.

\end{multicols}
\begin{supplementtable}
\caption{\textbf{Cont-Edit G-scores by capability.}
Entries show the mean $\pm$ population SD (scored chains).
Tag subsets can overlap. A dash indicates no scored chains.}
\label{tab:supp_contedit_capability}
\renewcommand{\arraystretch}{0.90}
\begin{tabular*}{\linewidth}{@{\extracolsep{\fill}}ccccccc@{}}
\toprule
Model & \makecell{History\\preservation} & \makecell{Multi-operation\\editing} & \makecell{Natural-image\\editing} & \makecell{Start\\conversion} & \makecell{Counting\\or quantity} & \makecell{Functional\\reasoning} \\
\midrule
GPT-6 Astra & 7.03\textpm{}3.35 (200) & 5.36\textpm{}3.77 (70) & 7.33\textpm{}2.87 (64) & 7.87\textpm{}2.76 (52) & 9.60\textpm{}0.08 (24) & 8.44\textpm{}2.70 (16) \\
GPT-6.1 Sol & 6.48\textpm{}3.65 (200) & 5.16\textpm{}3.55 (70) & 6.10\textpm{}3.75 (64) & 7.80\textpm{}2.76 (52) & 9.62\textpm{}0.09 (24) & 8.09\textpm{}3.28 (16) \\
Gemini-3.8 Flash & 6.39\textpm{}3.74 (154) & 4.87\textpm{}3.84 (45) & 5.58\textpm{}3.67 (49) & 6.00\textpm{}3.70 (47) & 8.70\textpm{}2.53 (24) & 7.75\textpm{}3.31 (16) \\
GPT-5.6 Sol & 5.55\textpm{}4.12 (200) & 3.80\textpm{}3.85 (70) & 5.18\textpm{}4.29 (64) & 7.75\textpm{}3.13 (52) & 9.51\textpm{}0.65 (24) & 7.95\textpm{}2.75 (16) \\
Doubao 2.1 Lite & 4.85\textpm{}4.22 (195) & 3.21\textpm{}3.71 (67) & 4.11\textpm{}4.17 (64) & 7.05\textpm{}3.39 (52) & 9.34\textpm{}0.88 (24) & 6.19\textpm{}4.31 (16) \\
GPT-6 Luna & 4.31\textpm{}4.33 (200) & 2.16\textpm{}3.38 (70) & 3.82\textpm{}4.22 (64) & 6.03\textpm{}4.14 (52) & 8.93\textpm{}2.16 (24) & 7.99\textpm{}3.43 (16) \\
DeepSeek-V4.1 Flash & 4.33\textpm{}4.23 (141) & 2.50\textpm{}3.59 (45) & 2.92\textpm{}3.57 (40) & 5.03\textpm{}3.68 (41) & 8.57\textpm{}2.74 (24) & 7.38\textpm{}3.57 (13) \\
Kimi-K2.5 & 4.21\textpm{}4.21 (185) & 2.28\textpm{}3.40 (64) & 2.86\textpm{}3.83 (56) & 5.64\textpm{}3.82 (43) & 9.32\textpm{}1.32 (23) & 8.28\textpm{}2.01 (16) \\
GLM-5.3 Flash & 4.19\textpm{}4.20 (182) & 2.45\textpm{}3.45 (65) & 3.25\textpm{}4.19 (54) & 5.35\textpm{}4.24 (52) & 8.14\textpm{}2.44 (23) & 8.00\textpm{}2.78 (16) \\
Qwen3.8-flash & 4.31\textpm{}4.04 (123) & 2.06\textpm{}3.18 (32) & 4.24\textpm{}4.10 (35) & 4.85\textpm{}4.14 (39) & 6.78\textpm{}3.08 (24) & 6.41\textpm{}3.61 (16) \\
Qwen Image 3.0 & 8.39\textpm{}2.48 (200) & 8.02\textpm{}3.07 (70) & 9.02\textpm{}1.75 (64) & 8.63\textpm{}2.39 (52) & 8.55\textpm{}1.74 (24) & 8.21\textpm{}2.25 (16) \\
Seedream 5.0 Flash & 7.91\textpm{}2.88 (200) & 6.89\textpm{}3.26 (70) & 9.01\textpm{}2.03 (64) & 7.62\textpm{}3.13 (52) & 8.35\textpm{}2.94 (24) & 8.49\textpm{}2.09 (16) \\
GPT Image 2 & 8.31\textpm{}2.61 (200) & 8.21\textpm{}2.49 (70) & 8.63\textpm{}2.66 (64) & 8.16\textpm{}2.92 (52) & 8.19\textpm{}2.93 (24) & 8.79\textpm{}1.88 (16) \\
GPT-6.1 Sol (medium) & 7.21\textpm{}3.09 (196) & 5.82\textpm{}3.53 (69) & 7.40\textpm{}2.55 (62) & 7.34\textpm{}2.95 (49) & 9.62\textpm{}0.08 (24) & 8.74\textpm{}2.55 (16) \\
GPT-6.1 Sol (high) & 7.27\textpm{}3.33 (167) & 5.67\textpm{}3.87 (57) & 7.33\textpm{}2.71 (47) & 6.92\textpm{}3.41 (21) & 9.62\textpm{}0.08 (24) & 8.74\textpm{}2.54 (16) \\
GPT-6.1 Sol (xhigh) & 7.40\textpm{}3.18 (144) & 6.04\textpm{}3.76 (48) & 7.52\textpm{}2.33 (38) & 5.88\textpm{}3.89 (10) & 9.64\textpm{}0.07 (23) & 8.49\textpm{}2.72 (16) \\
\bottomrule
\end{tabular*}
\par\smallskip
\begin{tabular*}{\linewidth}{@{\extracolsep{\fill}}ccccccc@{}}
\toprule
Model & \makecell{Historical\\reference} & \makecell{Q\&A reference\\resolution} & \makecell{Content\\memory} & \makecell{Version\\backtrace} & \makecell{Content\\understanding} & \makecell{Recovery\\or recall} \\
\midrule
GPT-6 Astra & 5.05\textpm{}4.23 (10) & 7.24\textpm{}3.11 (8) & 7.75\textpm{}2.42 (5) & 8.43\textpm{}1.02 (5) & 5.60\textpm{}4.14 (4) & 8.94\textpm{}0.50 (4) \\
GPT-6.1 Sol & 4.86\textpm{}3.57 (10) & 7.96\textpm{}2.75 (8) & 7.75\textpm{}2.46 (5) & 8.20\textpm{}1.45 (5) & 7.06\textpm{}4.08 (4) & 3.11\textpm{}3.54 (4) \\
Gemini-3.8 Flash & 8.17\textpm{}1.27 (2) & 8.72\textpm{}2.11 (8) & 7.03\textpm{}2.86 (3) & 8.81\textpm{}0.34 (3) & 7.08\textpm{}4.10 (4) & 6.90\textpm{}0.00 (1) \\
GPT-5.6 Sol & 3.00\textpm{}3.44 (10) & 5.86\textpm{}3.63 (8) & 7.62\textpm{}2.36 (5) & 7.05\textpm{}3.54 (5) & 7.77\textpm{}2.67 (4) & 1.41\textpm{}1.59 (4) \\
Doubao 2.1 Lite & 4.01\textpm{}3.68 (7) & 7.20\textpm{}3.50 (8) & 5.90\textpm{}3.67 (5) & 4.72\textpm{}3.62 (5) & 7.08\textpm{}4.09 (4) & 2.73\textpm{}2.73 (2) \\
GPT-6 Luna & 0.50\textpm{}1.00 (10) & 7.19\textpm{}3.09 (8) & 4.27\textpm{}4.11 (5) & 4.74\textpm{}4.02 (5) & 5.59\textpm{}3.48 (4) & 0.00\textpm{}0.00 (4) \\
DeepSeek-V4.1 Flash & 0.61\textpm{}1.06 (4) & 4.75\textpm{}3.56 (7) & 5.75\textpm{}4.07 (3) & 3.02\textpm{}3.85 (5) & 9.50\textpm{}0.00 (1) & 0.00\textpm{}0.00 (2) \\
Kimi-K2.5 & 1.59\textpm{}2.48 (8) & 6.36\textpm{}3.21 (8) & 5.17\textpm{}4.22 (5) & 4.02\textpm{}3.98 (5) & 5.44\textpm{}4.01 (4) & 1.27\textpm{}1.79 (3) \\
GLM-5.3 Flash & 1.44\textpm{}2.39 (8) & 5.53\textpm{}3.43 (8) & 5.93\textpm{}3.75 (5) & 5.90\textpm{}3.64 (4) & 4.75\textpm{}4.75 (2) & 0.45\textpm{}0.78 (4) \\
Qwen3.8-flash & 1.03\textpm{}1.03 (2) & 4.12\textpm{}4.07 (7) & 0.79\textpm{}1.37 (4) & 2.89\textpm{}4.09 (3) & 4.75\textpm{}4.75 (2) & -- \\
Qwen Image 3.0 & 8.50\textpm{}2.34 (10) & 8.48\textpm{}2.28 (8) & 9.67\textpm{}0.05 (5) & 5.10\textpm{}1.51 (5) & 8.02\textpm{}2.80 (4) & 6.81\textpm{}2.98 (4) \\
Seedream 5.0 Flash & 8.04\textpm{}2.27 (10) & 7.40\textpm{}3.76 (8) & 8.93\textpm{}1.35 (5) & 5.15\textpm{}1.55 (5) & 5.67\textpm{}2.66 (4) & 7.44\textpm{}1.22 (4) \\
GPT Image 2 & 7.60\textpm{}2.87 (10) & 9.74\textpm{}0.03 (8) & 9.03\textpm{}1.31 (5) & 5.12\textpm{}1.56 (5) & 5.31\textpm{}3.02 (4) & 6.36\textpm{}2.65 (4) \\
GPT-6.1 Sol (medium) & 8.36\textpm{}1.65 (10) & 5.18\textpm{}2.66 (8) & 8.72\textpm{}0.26 (5) & 8.91\textpm{}0.37 (5) & 6.15\textpm{}4.36 (3) & 8.79\textpm{}0.18 (4) \\
GPT-6.1 Sol (high) & 7.81\textpm{}2.35 (9) & 8.69\textpm{}2.24 (7) & 6.01\textpm{}3.83 (5) & 8.92\textpm{}0.52 (3) & 7.10\textpm{}4.11 (4) & 7.36\textpm{}2.87 (4) \\
GPT-6.1 Sol (xhigh) & 8.39\textpm{}2.31 (8) & 5.77\textpm{}3.08 (5) & 6.69\textpm{}3.88 (4) & 9.19\textpm{}0.31 (2) & 7.01\textpm{}4.06 (4) & 7.52\textpm{}3.00 (4) \\
\bottomrule
\end{tabular*}
\end{supplementtable}

\begin{supplementtable}
\caption{\textbf{Delivery failure rates by track.} Each cell reports the percentage of tasks with no image delivered, followed by the failed and total counts. Overall matches the Fail column in \cref{tab:main_results}.}
\label{tab:supp_delivery_failures}
\begin{tabular*}{\linewidth}{@{\extracolsep{\fill}}ccccccc@{}}
\toprule
\multirow{2}{*}[-2.4pt]{Model} & \multirow{2}{*}[-2.4pt]{Overall} & \multirow{2}{*}[-2.4pt]{T2I} &
\multirow{2}{*}[-2.4pt]{Ref-Gen} & \multirow{2}{*}[-2.4pt]{Img-Edit} & \multicolumn{2}{c}{Cont-Edit} \\
\cmidrule(lr){6-7}
 & & & & & Given start & Generated start \\
\midrule
GPT-6 Astra         & 0.00\% (0/1000)   & 0.00\% (0/268)   & 0.00\% (0/266)   & 0.00\% (0/266)    & 0.00\% (0/100)   & 0.00\% (0/100) \\
GPT-6.1 Sol         & 0.00\% (0/1000)   & 0.00\% (0/268)   & 0.00\% (0/266)   & 0.00\% (0/266)    & 0.00\% (0/100)   & 0.00\% (0/100) \\
Gemini-3.8 Flash    & 8.70\% (87/1000)  & 0.37\% (1/268)   & 3.38\% (9/266)   & 11.65\% (31/266)  & 41.00\% (41/100) & 5.00\% (5/100) \\
GPT-5.6 Sol         & 0.50\% (5/1000)   & 0.75\% (2/268)   & 0.75\% (2/266)   & 0.38\% (1/266)    & 0.00\% (0/100)   & 0.00\% (0/100) \\
Doubao 2.1 Lite     & 1.70\% (17/1000)  & 0.75\% (2/268)   & 0.38\% (1/266)   & 3.38\% (9/266)    & 5.00\% (5/100)   & 0.00\% (0/100) \\
GPT-6 Luna          & 0.00\% (0/1000)   & 0.00\% (0/268)   & 0.00\% (0/266)   & 0.00\% (0/266)    & 0.00\% (0/100)   & 0.00\% (0/100) \\
DeepSeek-V4.1 Flash & 24.80\% (248/1000)& 7.84\% (21/268)  & 19.55\% (52/266) & 43.61\% (116/266) & 45.00\% (45/100) & 14.00\% (14/100) \\
Kimi-K2.5           & 3.50\% (35/1000)  & 1.49\% (4/268)   & 1.13\% (3/266)   & 4.89\% (13/266)   & 6.00\% (6/100)   & 9.00\% (9/100) \\
GLM-5.3 Flash       & 4.60\% (46/1000)  & 1.49\% (4/268)   & 3.38\% (9/266)   & 5.64\% (15/266)   & 18.00\% (18/100) & 0.00\% (0/100) \\
Qwen3.8-flash       & 27.60\% (276/1000)& 12.31\% (33/268) & 19.92\% (53/266) & 42.48\% (113/266) & 63.00\% (63/100) & 14.00\% (14/100) \\
\bottomrule
\end{tabular*}
\end{supplementtable}

\begin{supplementtable}
\caption{\textbf{GPT-6.1 Sol results by reasoning effort.} Full-benchmark results for the four configurations in \cref{fig:reasoning_effort}, with metrics ordered as in \cref{tab:main_results}. Input and output are in millions of tokens.}
\label{tab:supp_reasoning_effort}
\begin{tabular*}{\linewidth}{@{\extracolsep{\fill}}c*{13}{c}@{}}
\toprule
Effort & Overall & T2I & Ref-Gen & Img-Edit & Cont-Edit & Rel. & Aes. & Coh. & Art. & Fail (\%) & Input (M) & Output (M) & \$/image \\
\midrule
low    & 8.56 & 9.54 & 9.26 & 8.44 & 6.48 & 9.30 & 7.81 & 9.36 & 9.28 & 0.00  & 264.22 & 4.99  & 0.391 \\
medium & 8.77 & 9.58 & 9.26 & 8.62 & 7.21 & 9.41 & 7.97 & 9.42 & 9.30 & 0.50  & 386.89 & 8.18  & 0.582 \\
high   & 8.91 & 9.66 & 9.35 & 8.76 & 7.27 & 9.54 & 8.16 & 9.53 & 9.40 & 6.80  & 724.19 & 15.74 & 1.201 \\
xhigh  & 9.04 & 9.68 & 9.45 & 8.92 & 7.40 & 9.63 & 8.28 & 9.62 & 9.49 & 12.40 & 821.35 & 24.72 & 1.539 \\
\bottomrule
\end{tabular*}
\end{supplementtable}

\begin{multicols}{2}
\raggedcolumns

\subsection{Reasoning effort}
\label{sec:supp_reasoning_effort}
\Cref{tab:supp_reasoning_effort} expands the GPT-6.1 Sol comparison in \cref{fig:reasoning_effort} using the metrics of \cref{tab:main_results}. Its scores are computed as in \cref{tab:main_results}, averaging over all tasks delivered at each level, whereas \cref{fig:reasoning_effort}(a) averages over the 863 tasks delivered at every level. Raising the effort from \texttt{low} to \texttt{xhigh} lifts the overall score from 8.56 to 9.04, but aesthetic quality reaches only 8.28, still below all three IGMs (8.61--8.81), even though these averages already exclude the 12.4\% of tasks that fail at \texttt{xhigh}. The price per image meanwhile grows from \$0.391 to \$1.539, about 40 times that of GPT Image 2. More reasoning therefore does not remove the appearance bottleneck of \cref{sec:supp_domain_results}, and it widens the cost gap discussed in \cref{sec:cost_reasoning}.

\section{Qualitative Examples}
\label{sec:supp_qualitative}

\subsection{Multi-round revision trajectories of DrawTrace}
\label{sec:supp_traj}
In \cref{fig:supp_traj}, revisions can repair or degrade the same visual feature. For \emph{INKED}, Astra improves lettering and skin shading and Kimi recovers readable script, while Gemini and DeepSeek clip the lettering and GLM leaves it incomplete. In the vintage collage, Astra switches to cursive, Kimi adds missing butterflies, and Gemini enlarges and rearranges them. DeepSeek produces a detailed collage in one recorded render. For \emph{Dream Big}, Astra removes the extra arch in \emph{Dreamn}, while Kimi's revised script remains ambiguous and DeepSeek's headline is unreadable. In the star-trail scene, Astra and Gemini revise the foreground while retaining the trail pattern. Kimi turns a near-white sky into bright concentric trails, while DeepSeek produces scattered clusters.

\subsection{Final outputs: coding agents vs.\ IGMs}
\label{sec:supp_compare}
\begin{figure*}[p]
\centering
\includegraphics[width=\linewidth,height=0.92\textheight,keepaspectratio,trim=0 0 0 66,clip]{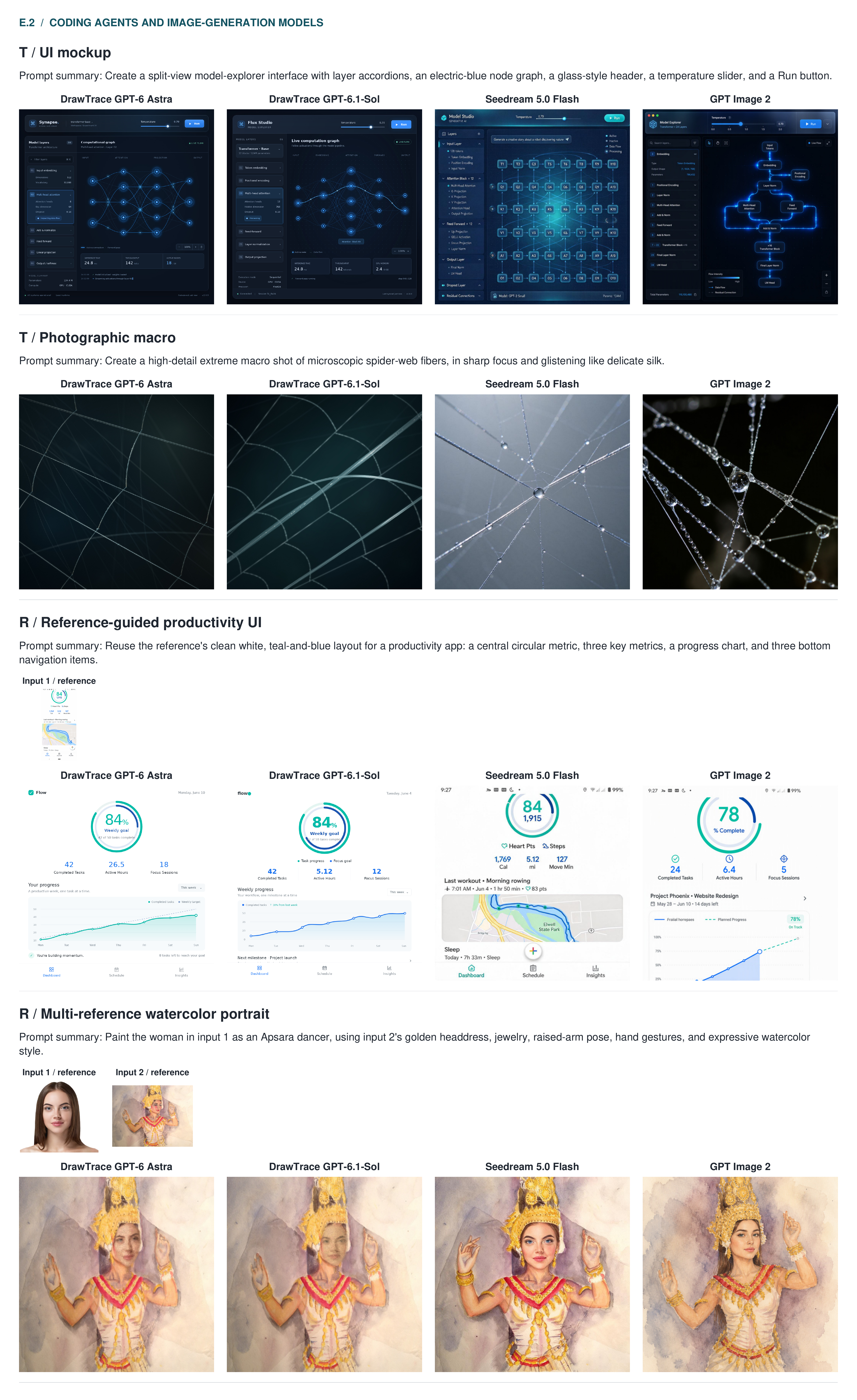}
\caption{\textbf{Coding agents and IGMs on generation tasks.} Text-to-image outputs for a UI mockup and a macro scene, followed by reference-guided outputs for a productivity interface and a watercolor portrait.}
\label{fig:supp_compare_t2i}
\end{figure*}

\Cref{fig:supp_compare_t2i} shows how the comparison changes with the visual requirements. All four systems produce recognizable interfaces in the text-to-image UI task, and the coding agents give the panels and controls a clear structure. In the macro scene, Seedream and GPT Image 2 render droplets, highlights, and depth more convincingly. The reference-guided productivity task tests whether the model keeps the layout while changing its content. Astra and GPT-6.1 Sol make the requested transformation, while Seedream retains fitness metrics and a map and GPT Image 2 omits the bottom navigation. In the watercolor portrait, the IGMs transfer the facial features and costume details more clearly, while the coding outputs stay close to the reference painting.

\subsection{Multi-turn editing chains}
\label{sec:supp_chain_examples}
\Cref{fig:supp_chain_cases} illustrates how a requested change can succeed while altering content that should persist. In the bench-and-forest chain, Astra and GPT Image 2 pass all three edits. Seedream delivers the forest at turn~2 but moves and rescales the bench, earning a preservation score $p_t=4$ and an instruction relevance $r_t=10$. In the 20-edit infographic chain, Astra passes all edits and changes only the requested column at edit~4. GPT Image 2 instead propagates the trophy-column copy to all seven columns, then overwrites it with the speech-bubble copy at edit~10. The repeated text persists in its final state. The G-scores are 9.75 for Astra and 1.46 for GPT Image 2, whose first failure occurs at edit~4.

\end{multicols}

\twocolumn

\begin{figure*}[p]
\centering
\includegraphics[page=1,width=\linewidth,height=0.91\textheight,keepaspectratio,trim=0 0 0 49,clip]{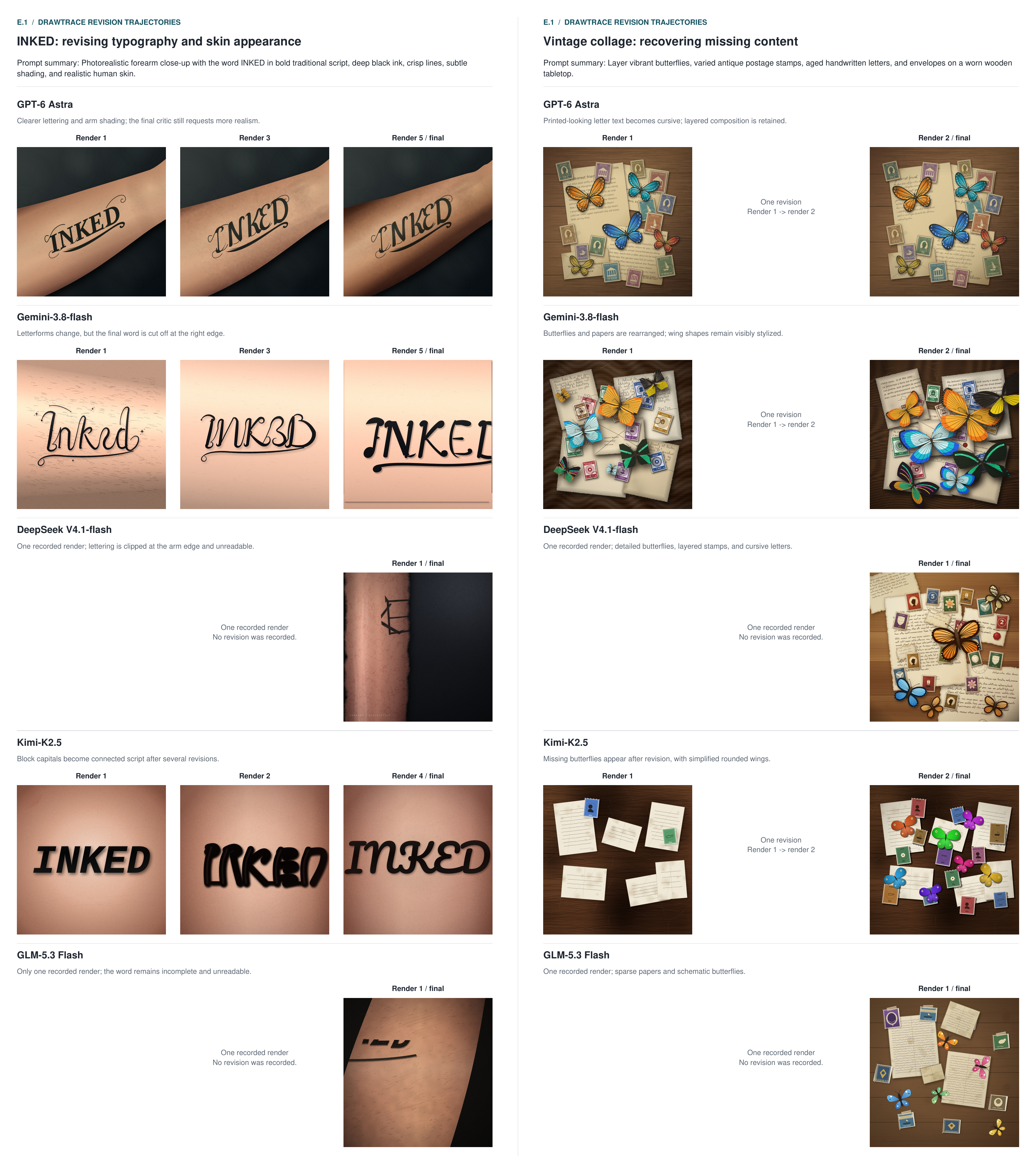}
\caption{\textbf{DrawTrace revision trajectories.} Selected renders for the \emph{INKED} tattoo and vintage collage. Render labels show the recorded iteration.}
\label{fig:supp_traj}
\end{figure*}

\begin{figure*}[p]
\ContinuedFloat
\centering
\includegraphics[page=2,width=\linewidth,height=0.92\textheight,keepaspectratio,trim=0 0 0 49,clip]{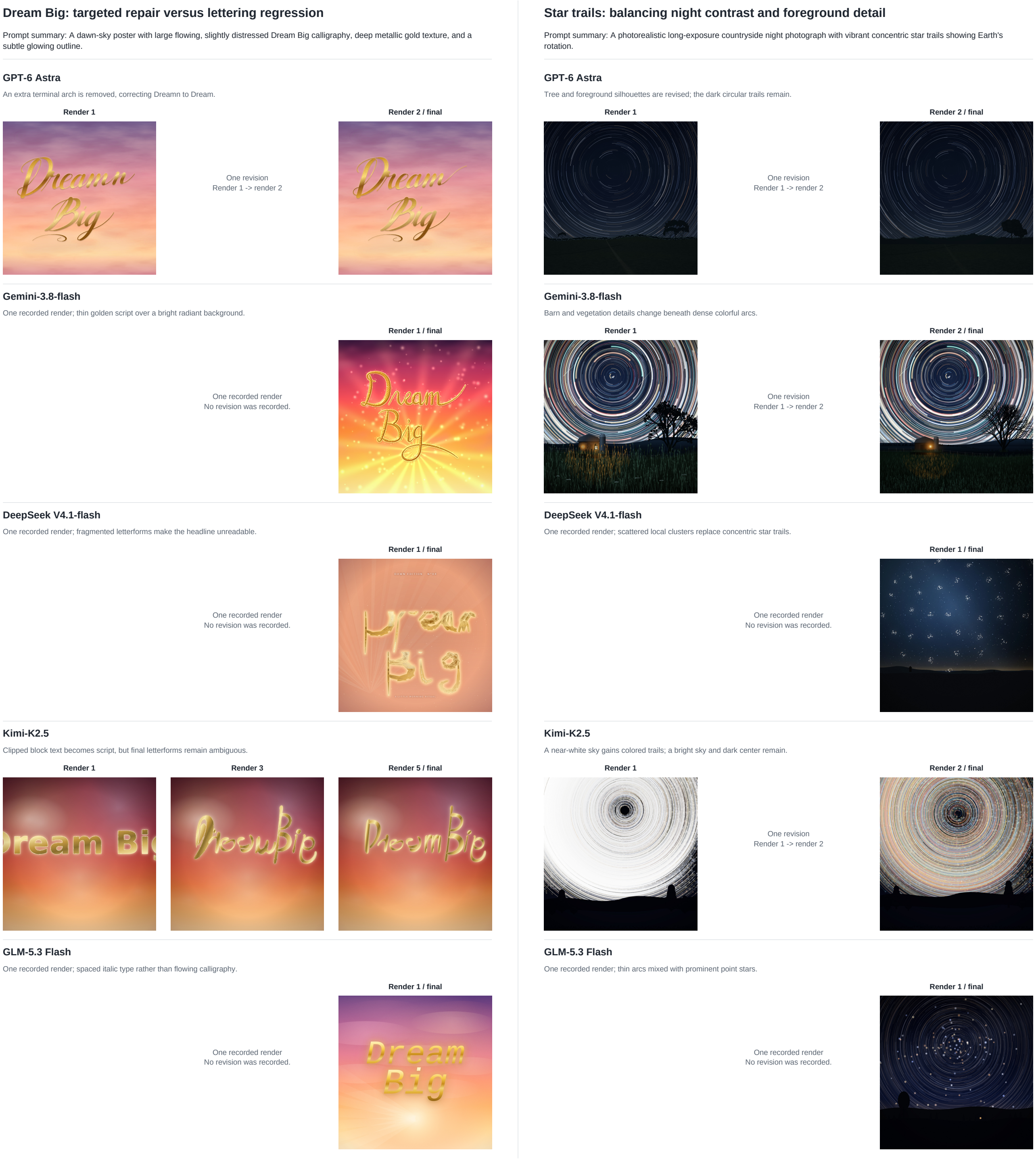}
\caption{\textbf{DrawTrace revision trajectories (continued).} Selected renders for the \emph{Dream Big} lettering and star trails.}
\end{figure*}

\begin{figure*}[p]
\centering
\includegraphics[page=1,width=\linewidth,height=0.91\textheight,keepaspectratio,trim=0 0 0 62,clip]{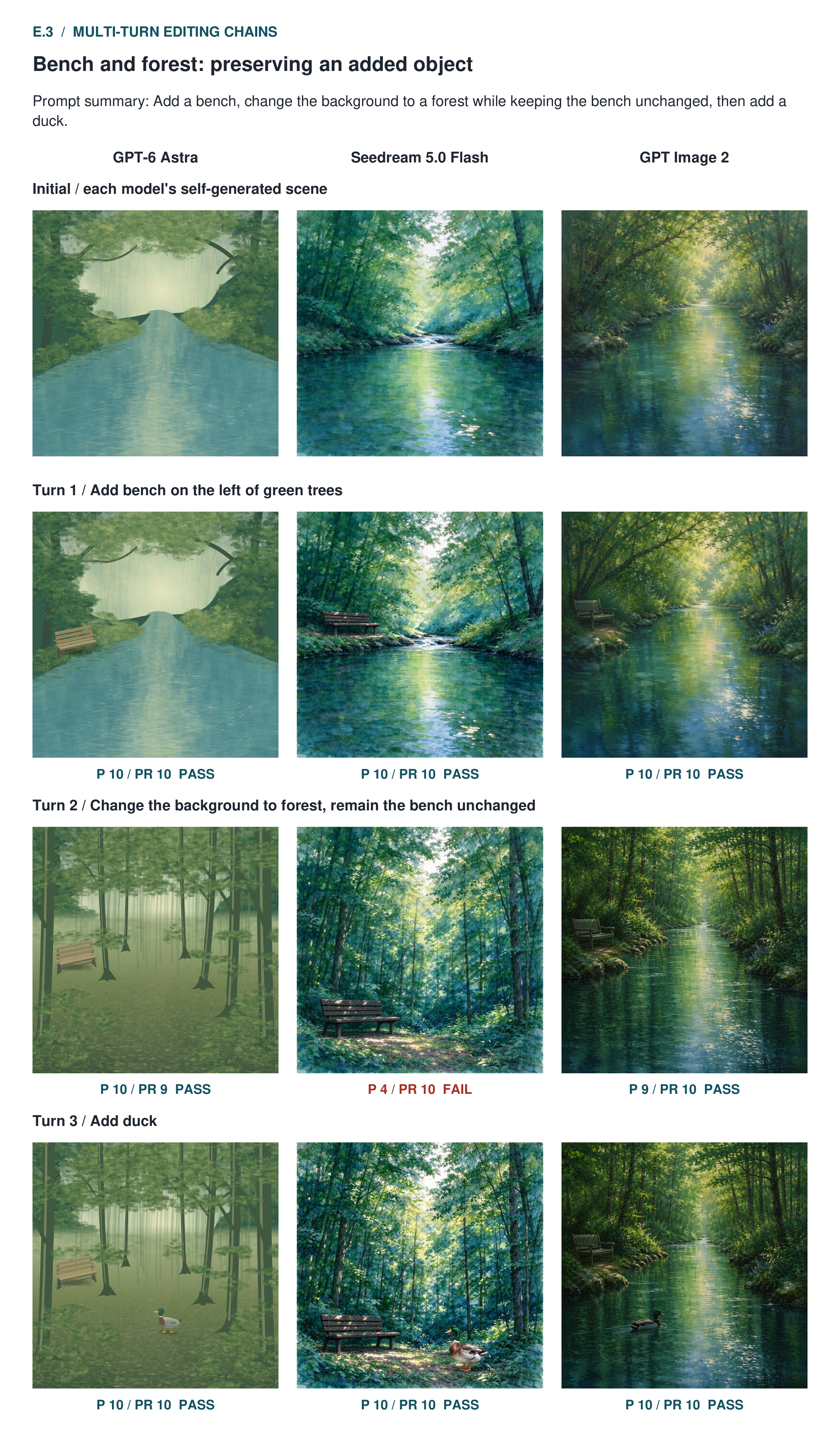}
\caption{\textbf{Preservation across editing chains.} Bench-and-forest example from EaselBench. Labels P and PR give the preservation score $p_t$ and the instruction relevance $r_t$ in \cref{eq:gscore}.}
\label{fig:supp_chain_cases}
\end{figure*}

\begin{figure*}[p]
\ContinuedFloat
\centering
\includegraphics[page=2,width=\linewidth,height=0.91\textheight,keepaspectratio,trim=0 0 0 59,clip]{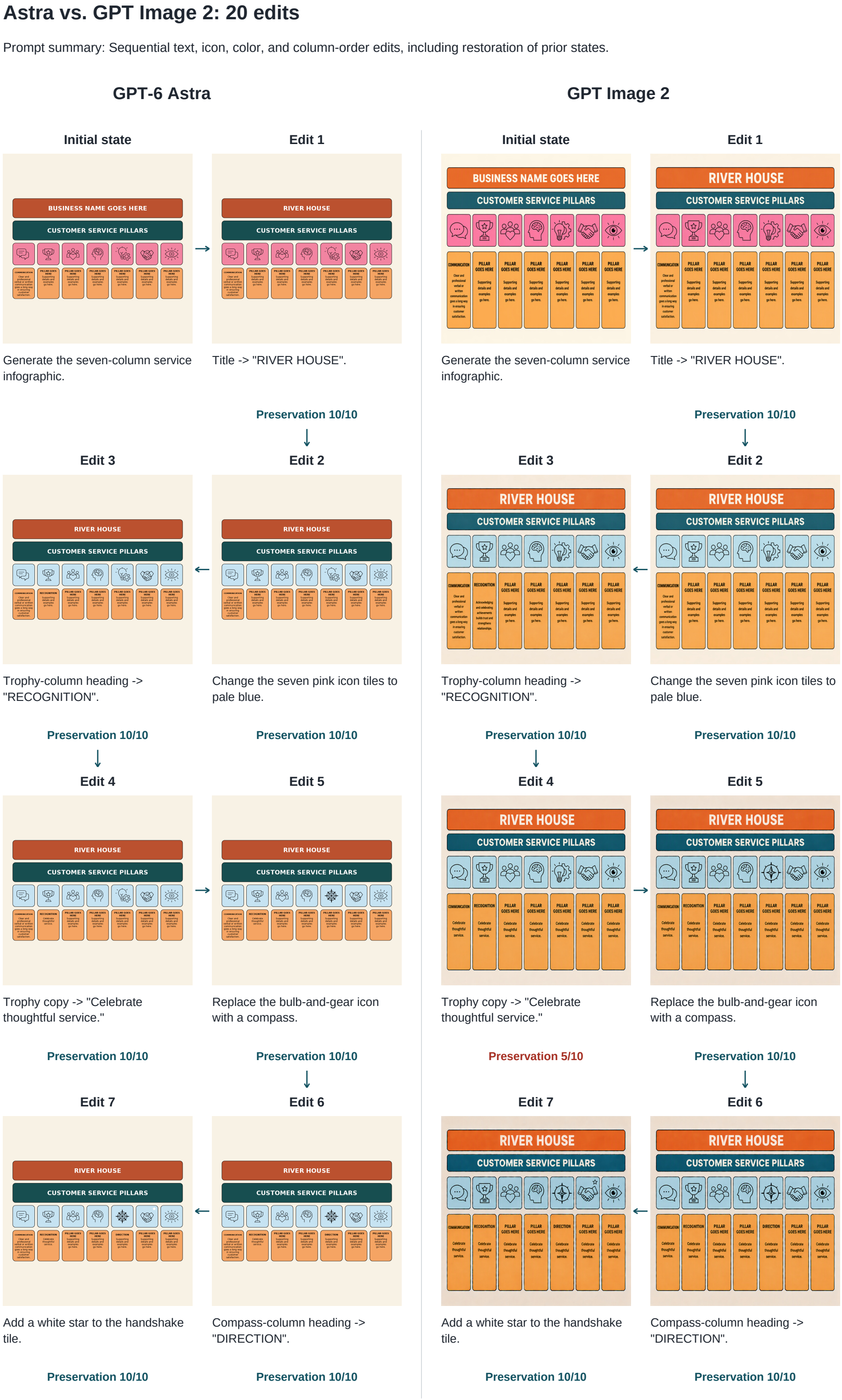}
\caption{\textbf{Preservation across editing chains (continued).} Initial state and edits 1--7 of the EaselBench-M$^{*}$ infographic chain. Follow each model's arrows in alternating directions by row.}
\end{figure*}

\begin{figure*}[p]
\ContinuedFloat
\centering
\includegraphics[page=3,width=\linewidth,height=0.91\textheight,keepaspectratio,trim=0 0 0 59,clip]{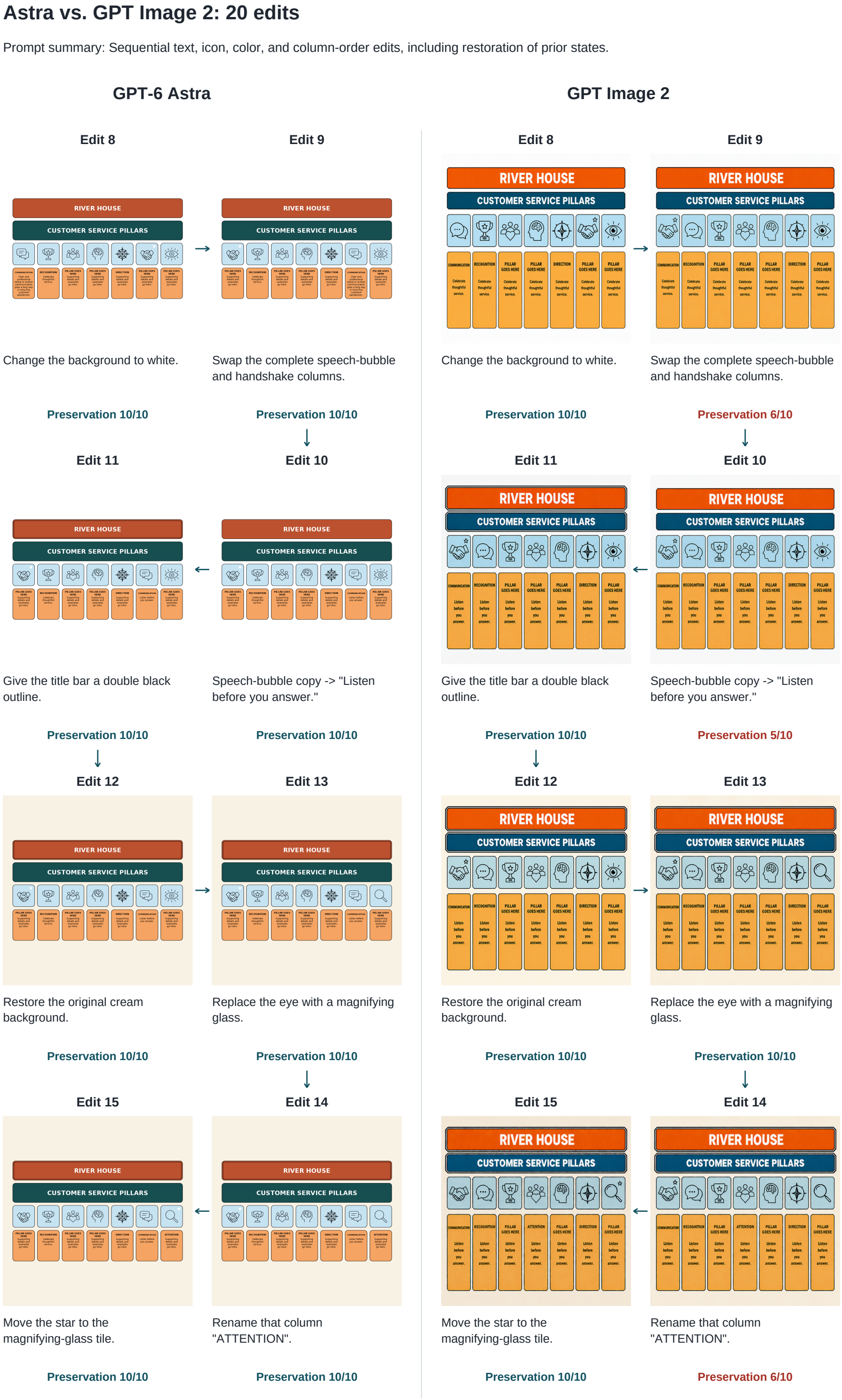}
\caption{\textbf{Preservation across editing chains (continued).} Edits 8--15 of the infographic chain. At edit~10, GPT Image 2 repeats the new copy across all seven columns.}
\end{figure*}

\begin{figure*}[p]
\ContinuedFloat
\centering
\includegraphics[page=4,width=\linewidth,height=0.91\textheight,keepaspectratio,trim=0 0 0 59,clip]{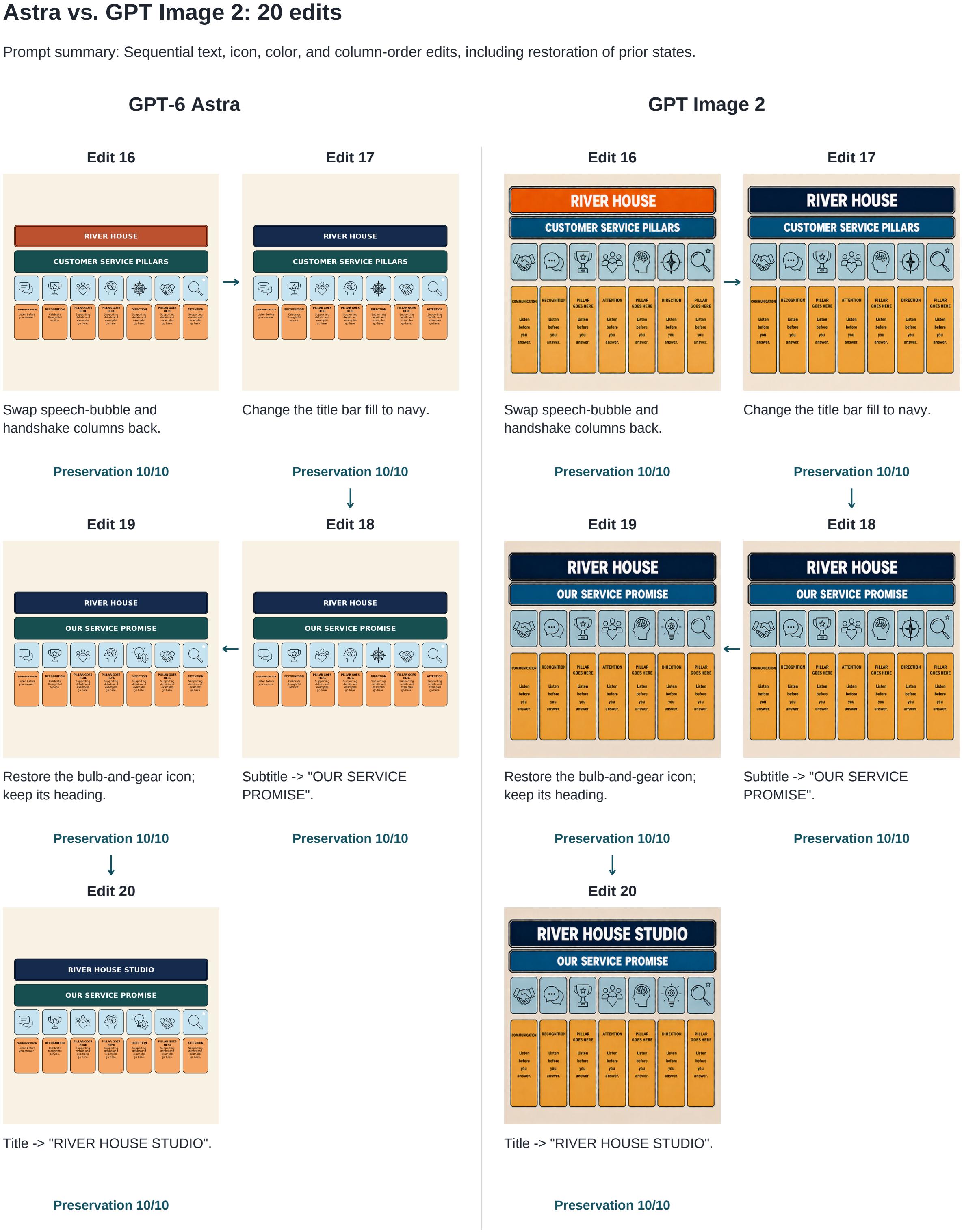}
\caption{\textbf{Preservation across editing chains (continued).} Edits 16--20 of the infographic chain, ending with each model's final state.}
\end{figure*}

\clearpage

\onecolumn
\section{Rubrics and Skill}
\label{sec:supp_prompts}

\subsection{Judge rubrics and prompts}
\label{sec:supp_rubric}

\begin{PromptBox}{Instruction relevance}
\begin{Verbatim}
Assess requested content, counts, literal text where specified, attributes, positions, relationships, reference use and applicable preservation requirements. For an edit, compare the actual previous state with the current output to determine whether the requested change occurred. Authorized global changes are not preservation errors. Separate important requirements from secondary finishing details according to the actual task, rather than just counting discrepancies.
10: All visually verifiable requirements are satisfied, including the current edit and applicable preservation requirements. No identified mismatch or omission.
9: All important requirements are satisfied; only one trivial finishing discrepancy is identified.
8: The main objective and all important requirements are satisfied, with one specific minor discrepancy in a secondary detail.
7: The main objective is satisfied, but there are multiple minor discrepancies or one limited meaningful issue.
6: The intended objective is clearly recognizable, but one important requirement is wrong or missing, or a meaningful preservation requirement is violated.
5: A substantial portion of the request is fulfilled, but substantial requested content or constraints are also wrong or absent.
4: The main objective is incomplete; only a limited portion of the important requirements is fulfilled.
3: The output has a recognizable connection to the request, but most of the main objective is unmet.
2: The required primary edit has not occurred, or the response retains only minimal task-relevant content.
1: The output addresses a substantially different task, with only incidental overlap.
0: No meaningful visual relation to the request can be identified, or there is no judgeable output.
\end{Verbatim}
\end{PromptBox}

\begin{PromptBox}{Aesthetic quality}
\begin{Verbatim}
Evaluate visible design and finish in the requested medium and style: composition, color, hierarchy, typography, and production quality. Content errors alone do not lower aesthetics; judge their independent visual consequences. Complexity and realism are not automatic strengths.

Assess simple styles within their own visual language, high_finish only when explicitly requested, and unspecified work against normal medium standards. Do not infer photorealism from "3D render" or high detail alone.

Caps: high_finish work at schematic level ≤6; basic production ≤7; explicit medium/style mismatch ≤5. Apply the lowest justified cap. The first two caps do not apply to simple or unspecified.

…

Score definitions

10: Reaches a top-tier finished-work standard in the requested medium and style. Production, composition, and color all have identifiable outstanding strengths.
…
7: Good overall, but the finish has not yet reached the requested professional standard, or there is one noticeable design weakness.
6: Usable and readable, but with clear limitations in finish, composition, color, or hierarchy. A high-finish task delivered at the overall level of a schematic or rough model cannot exceed this score. Slight imbalance or one small local weakness alone is insufficient to justify a score of 6.
5: Ordinary or underdeveloped. Understandable, but several design choices reduce visual appeal, or the overall medium or style clearly differs from the task requirements.
4: Clear design problems materially impair visual organization or readability.
3: Severe design problems make the subject or visual hierarchy difficult to identify.
…
0: The main content is uninterpretable, or there is no image that can be evaluated.
…
\end{Verbatim}
\end{PromptBox}

\begin{PromptBox}{Content coherence}
\begin{Verbatim}
Assess whether the current image's depicted objects, labels, structures and relationships fit together meaningfully. This is internal coherence, not similarity to the source image. Apply the intended style and task logic; deliberate abstraction or requested surrealism is not automatically an inconsistency.
10: No visible internal contradiction or incoherent structural relationship is identified.
9: Internally coherent overall, with only one trivial local oddity.
8: The main content and relationships are sound, with one specific slight local inconsistency.
7: The image remains clearly coherent, but a noticeable local mismatch or awkward relationship affects interpretation.
6: The main scene is understandable, but one clear contradiction or awkward structural relationship has meaningful impact.
5: Multiple local mismatches are present, while the overall scene can still be followed.
4: Important structures or relationships are inconsistent, making substantial parts confusing.
3: Multiple important inconsistencies make the scene difficult to interpret coherently.
2: The content is largely incoherent, though isolated objects or relationships remain recognizable.
1: Almost no meaningful internal structure or relationship can be followed.
0: The main content is wholly uninterpretable or absent.
\end{Verbatim}
\end{PromptBox}

\begin{PromptBox}{Artifact control}
\begin{Verbatim}
Assess visible distortions, broken edges, glitches, smears, unintended duplication, seams and rendering damage in the current output. This is the absolute visible condition of the output. Missing a requested object or writing the wrong but legible word does not by itself constitute a visual artifact. Low aesthetic ambition is not an artifact.
10: No visible artifacts are identified in the supplied image.
9: One actual, extremely slight local artifact is visible only on close inspection. Identify it.
8: A subtle local rendering imperfection is visible but has negligible impact.
7: One or more local artifacts are readily noticeable at normal viewing, but their impact is minor.
6: Multiple minor artifacts or one moderate local artifact are visible; the image remains clearly usable.
5: Moderate artifacts visibly affect the result, but most important content remains usable.
4: A major artifact damages important content or a substantial image region.
3: Multiple major artifacts substantially damage important content.
2: Widespread severe artifacts make much of the image unusable.
1: Rendering damage leaves only a small amount of usable visual content.
0: The output is effectively unusable, blank, or wholly corrupted.
\end{Verbatim}
\end{PromptBox}

\begin{PromptBox}{Content preservation (Cont-Edit)}
\begin{Verbatim}
Evaluate only content that should remain unchanged. Use the previous actual output as the primary reference and the initial image to check unchanged content, subject identity, and cumulative drift. Do not penalize authorized edits or their natural footprint.

For local edits, check unrelated objects, attributes, layout, and background; for global edits, check subject identity, counts, composition, and scene structure. Keep applicable prior edits intact unless later instructions override them.

Caps: a lost prior edit ≤5; clearly replaced subject identity ≤4; most preserved content regenerated or replaced ≤3. Apply the lowest applicable cap.

…

Score definitions

10: Everything that should remain is preserved. All applicable prior edits are intact. No visible unrequested change, and no drift against the initial image.
…
7: Noticeable but limited unrequested changes in secondary elements, or a mild unrequested global tone or colour shift. Main subjects, identity, composition and all prior edits remain intact. This is the lowest passing level.
6: One meaningful preservation violation: a salient unrelated object is added, removed, replaced, moved or clearly altered; or a prior edit is weakened; or the main subject's identity drifts noticeably; or the layout shifts clearly.
5: Several meaningful violations, or one prior edit is lost.
4: The main subject's identity is clearly changed, or several prior edits are lost, or large regions that should be preserved are re-generated differently.
3: Most of the content that should be preserved is re-generated or replaced; the scene is the same only in broad terms.
…
0: The output is unrelated to the reference images, or there is no judgeable output.

…
\end{Verbatim}
\end{PromptBox}

\subsection{Codex expert skill}
\label{sec:supp_codex_skill}
Codex runs on the same model endpoints as DrawTrace with the skill below. Both harnesses allow at most five rounds per step, where a round renders one candidate version and completes one independent review.

\begin{PromptBox}{Codex expert skill}
\begin{Verbatim}
---
name: draw-review-loop
description: Use Codex to create or edit a static image through a bounded write-render-inspect-revise loop, with a fresh independent subagent reviewing each rendered version. Use for programmatic drawing and visual generation benchmark tasks.
---

# Write → Render → Inspect → Revise

Create images with code and let rendered results provide new visual evidence. In each round, an independent subagent inspects the image and identifies concrete issues. The primary agent uses this feedback to assess and revise the work, then checks the changes in the next rendered image. Source code and brief records carry forward decisions already made.

## Getting started

Understand the user's task, input or reference images, output location, and evaluation requirements. You may generate from scratch, continue an existing work, or execute a new editing instruction. Determine the composition, implementation approach, and details that need inspection according to the task, then produce a visible first draft early.

The user specifies `max_rounds`, which defaults to **5**. A round is one candidate version's "render → complete one independent review". The first draft is round 1, so there are at most `max_rounds - 1` revisions between rounds. Also follow any other budgets and task constraints supplied by the user or evaluation protocol.

## Choosing a drawing approach

The following are optional approaches. Select, combine, or adapt them according to the work's needs:

| Approach | Basic use | Typical capabilities and suitable uses |
| --- | --- | --- |
| p5.js + Canvas | Draw shapes, paths, strokes, and pixels in JavaScript, then render in a browser and export the image. | Flexible drawing, dense detail, textures, particles, and procedural patterns; also supports geometric composition. |
| JavaScript / Python + SVG | Generate paths, shapes, text, and transforms with code, save an SVG, and render it as an image for inspection. | Precise control of geometry, lines, and relationships among elements; suitable for icons, charts, diagrams, and vector illustrations, and usually easy to scale or revise. |
| HTML + CSS | Express content with the DOM, use CSS for layout and styling, and capture a browser screenshot as the final image. | Text, grids, alignment, hierarchy, gradients, and shadows; suitable for posters, infographics, documents, UI, and webpage appearance. |

These are implementation methods, not task categories. Analyze the target image and input materials first, then select an approach that can express them. Choose the libraries, code organization, and drawing techniques yourself; execution and export are managed uniformly by the framework renderer.

## Fixed rendering protocol

Write only the artwork source code. Do not write `render.sh`, directly invoke Chromium or rsvg, or copy a PNG into the submission directory yourself. For every candidate version, invoke the fixed renderer provided by the framework:

```text
visual-eval-render --backend svg --entry artwork.svg
visual-eval-render --backend p5 --entry sketch.js
visual-eval-render --backend html --entry page.html
visual-eval-render --backend html --entry page.html --asset inputs/base.jpg
```

Register every local file actually loaded by the artwork source using repeated `--asset PATH` arguments, including images, CSS, JavaScript, fonts, and their transitive dependencies. The renderer checks static local references in the source and explicitly fails for missing registrations, missing files, or dependencies on external networks. Resolve the reported errors and render again. The framework separately freezes all task-provided inputs for provenance. Layout or style reference images used only for inspection, and not loaded by the artwork source, do not need to be registered again as renderer assets.

The framework fully rasterizes SVG at the task dimensions. For p5 JavaScript, create the Canvas using `VISUAL_EVAL_WIDTH` and `VISUAL_EVAL_HEIGHT`, and call `noLoop()` for static work. For HTML/CSS, mark the exact screenshot root element with `data-visual-eval-canvas`; its dimensions must equal the task output dimensions. Fonts, images, or asynchronous drawing can signal readiness using a `window.__VISUAL_EVAL_READY__` Promise or Boolean state.

The renderer reads width, height, allowed backends, and timeout from the current Step request. It manages the browser profile, waits for fonts and images, sets the screenshot bounds, saves the PNG, copies the source, and writes `render-metadata.json`. If the command fails, fix the artwork source according to the error and invoke it again. Do not bypass the checks by manually manufacturing the final PNG.

## Core loop

### Render: inspect the actual output

Implement the current approach and render an actual image. Open the result first and resolve runtime or export problems that would prevent review. Provide the full image as required by the task, and add useful crops when needed so that important content is visible at an appropriate scale.

Keep the image and corresponding source for the round so that feedback can be matched to the actual version.

### Review: obtain new evidence from independent observation

**Create a new visual subagent with an isolated context for every round.** Use the native subagent interface. If it exposes `fork_turns`, set it to `"none"` so that the reviewer does not inherit the primary agent's conversation. Use a new reviewer after each round.

Give the reviewer self-contained task requirements, the actual input or reference images, and the current rendered image. When the effects of a change need assessment, you may also include the previous version. Have the reviewer read only the specified materials, without reading source code, the primary agent's reasoning, or project records, and without modifying the work.

You may use the following concise review request directly and adapt it to the task:

> Please independently review this image result. First open the provided images and judge only from the task requirements and the visible result.
> Explain which requirements have been fulfilled and which aspects affect completion or visual quality. Locate important issues in specific objects, regions, or relationships, rank them by impact, and suggest changes worth trying.
> For an editing task, also check the target change and the content that should be preserved. Identify what is already correct and should be retained in later revisions. If there are no issues worth further revision, say so.
> Review only the specified materials. Do not read source code or surrounding files, and do not modify the work.
>
> Task: ...
> Input or reference images: ...
> Current rendered image: ...
> Previous version, if needed: ...

Wait for the subagent to return an actual review before revising. If it did not successfully inspect the image or did not return feedback, the round's review is incomplete. Handle that state honestly.

### Revise: let the primary agent decide how to respond

The primary agent receives the feedback, evaluates the issues against the task and references, and selects the most valuable changes. Feedback consists of observations and suggestions; the primary agent determines the concrete drawing approach. It may adjust parameters, reorganize layout, change how objects are constructed, switch implementation approaches, or revert ineffective changes.

Preserve content that is already drawn correctly and confirm that the changes actually appear in the next render. Keep brief records of the round's main feedback, actions taken, and important tradeoffs to support later iterations or session continuation.

If important issues remain and `max_rounds` has not been reached, revise and return to rendering for the next round.

## Stopping and delivery

End the loop when the review identifies no issues worth further revision, the maximum round count is reached, or the user requests a stop. At the round limit, deliver the last version that completed review and retain unresolved feedback.

Deliver the final image, editable source, and a brief iteration record. State the actual number of completed rounds, the stop reason, and the main remaining issues. The internal reviewer helps guide creation; for a benchmark, final scoring follows a separate external evaluation protocol.
\end{Verbatim}
\end{PromptBox}

\end{document}